\documentclass{article}
\ifdefined\XeTeXversion
  \usepackage[OT1]{fontenc}
\fi
\usepackage{microtype}
\usepackage{graphicx}
\usepackage{booktabs}
\usepackage[hyperfootnotes=false]{hyperref}

\usepackage[preprint]{icml2027}

\usepackage{amsmath,amssymb,mathtools,amsthm}
\usepackage{multirow,colortbl}
\usepackage[normalem]{ulem}
\usepackage{xurl}
\usepackage[capitalize,noabbrev]{cleveref}
\definecolor{tablegroup}{RGB}{235,235,235}
\definecolor{tableours}{RGB}{225,225,255}
\definecolor{accdropgray}{gray}{0.40}
\definecolor{attnObs}{HTML}{338CAF}
\definecolor{attnRea}{HTML}{E99B22}
\definecolor{attnLat}{HTML}{A33F80}

\definecolor{probegray}{gray}{0.55}
\newcommand{\offtarget}[1]{\textcolor{probegray}{#1}}

\newcommand{\accdrop}[2]{%
    #1\hspace{0.12em}%
    \raisebox{-0.35ex}{%
        \textcolor{accdropgray}{\scriptsize\ensuremath{#2}}%
    }%
}

\icmltitlerunning{ALWM: Accessible Latent World Modeling for Video Event Prediction}
\begin{document}
\twocolumn[
  \icmltitle{ALWM: Accessible Latent World Modeling for Video Event Prediction}
  \begin{icmlauthorlist}
    \icmlauthor{Daiqing Wu}{psy}
    \icmlauthor{Junqiao Wang}{psy}
    \icmlauthor{Yuman Wang}{uestc}
    \icmlauthor{Junjie Ke}{software}
    \icmlauthor{Runhao Zeng}{smbu}
    \icmlauthor{Guiguang Ding}{software}
    \icmlauthor{Sicheng Zhao}{psy}
  \end{icmlauthorlist}
  \icmlaffiliation{psy}{Department of Psychological and Cognitive Sciences, Tsinghua University}
  \icmlaffiliation{uestc}{School of Computer Science and Engineering, University of Electronic Science and Technology of China}
  \icmlaffiliation{software}{School of Software, Tsinghua University}
  \icmlaffiliation{smbu}{Shenzhen MSU-BIT University}
  \icmlcorrespondingauthor{Sicheng Zhao}{schzhao@tsinghua.edu.cn}
  \vskip 0.3in
]
\printAffiliationsAndNotice{}
\raggedbottom

\begin{abstract}
Video event prediction requires models to infer future events from observed video contexts, demanding internal world representations that support anticipation beyond basic perception. Existing approaches express these representations through textual descriptions or synthesized visual futures, but the former may omit predictive visual cues, while the latter incurs the cost of reconstructing incidental appearance details. Latent-space reasoning offers a compact alternative, yet accompanying textual context can overshadow latent states, risking a functional collapse back into language-space reasoning. To address this limitation, we develop a three-stage training framework comprising future latent alignment, latent-to-language decoding, and joint latent prediction and decoding. This framework yields ALWM (Accessible Latent World Modeling), a model that both encodes predictive event semantics in latent states and effectively uses these representations in downstream reasoning. Extensive experiments on FutureBench and TwiFF-Bench, complemented by analyses of latent representations and model behavior, demonstrate improved latent encoding and utilization, with performance gains extending from training-aligned extrapolation to interpolation and open-ended question answering. We hope these findings inform more effective internal world modeling for visual understanding and reasoning. Code: \url{https://github.com/wdqqdw/ALWM}.
\end{abstract}

\section{Introduction}\label{sec1}

\begin{figure*}[t]
    \centering
    \includegraphics[width=0.98\linewidth]{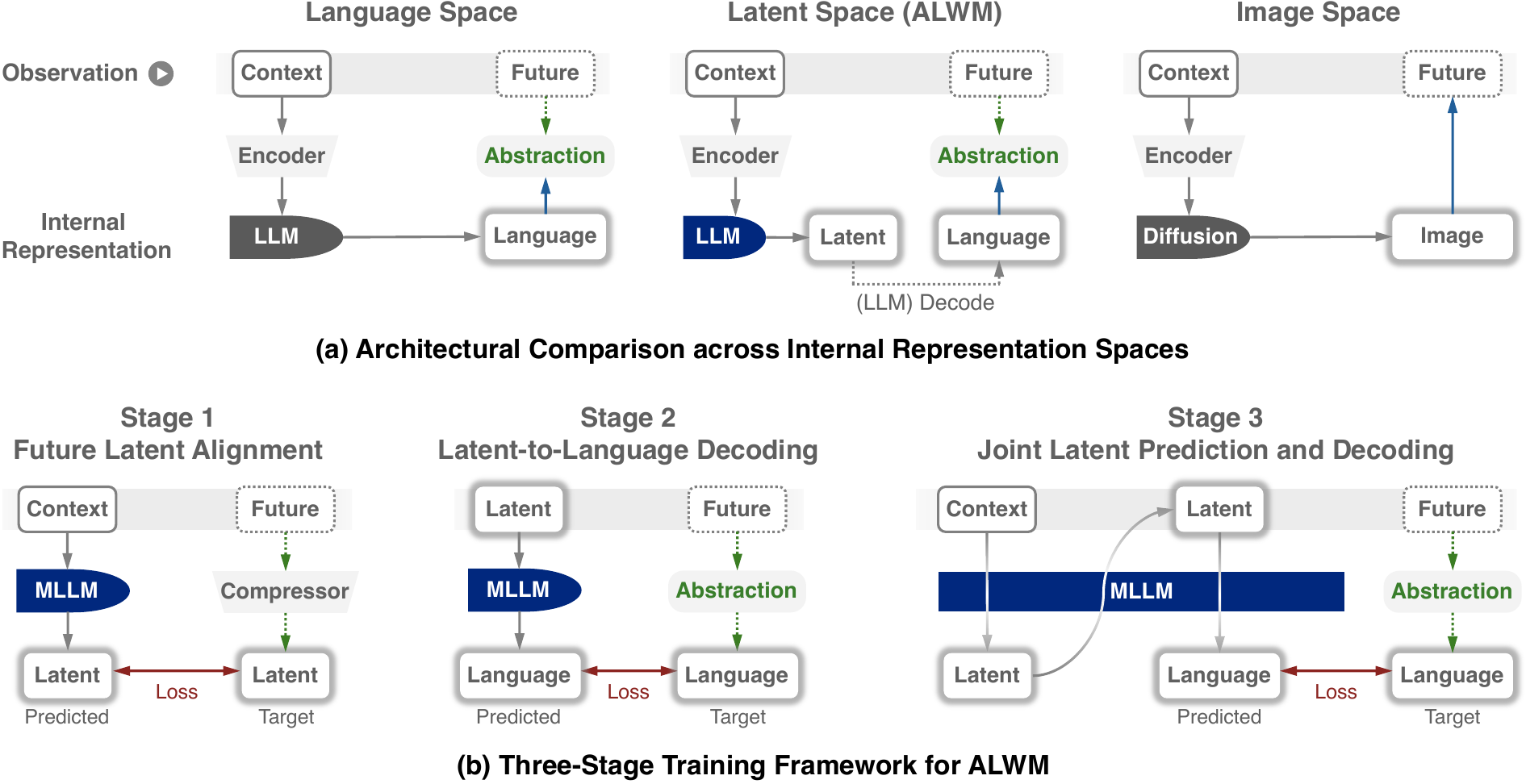}
    \caption{Overview of ALWM's architecture and training framework. (a) Given the observed context, ALWM generates latent states that can be decoded into linguistic abstractions of future events. (b) A three-stage training framework equips an MLLM with this capability through future latent alignment, latent-to-language decoding, and joint latent prediction and decoding.}
    \label{fig:1}
    \vskip -0.1in
\end{figure*}

Video event prediction (VEP) requires models to anticipate plausible future events from partial video observations~\citep{koppula2016anticipating,vondrick2016anticipating,lei2020vlep,wang2026nep}. Unlike perceptual tasks such as object detection~\citep{ren2015faster} and action recognition~\citep{simonyan2014twostream}, it emphasizes anticipatory reasoning, a human cognitive ability fundamental to purposeful interaction with a dynamic world. The human brain supports such anticipation by integrating visual observations with prior experience to form internal models of unfolding situations, enabling predictions about how these situations are likely to evolve~\citep{baldassano2017discovering}. For intelligent agents, a comparable capacity provides a foundation for planning, assessing potential consequences, and making informed decisions under uncertainty. Its importance to effective action in complex real-world environments has motivated rapidly growing interest~\citep{wang2026nep}.

Multimodal large language models (MLLMs)~\citep{yin2024survey} provide a computational framework for instantiating this capability through chain-of-thought (CoT) reasoning~\citep{li2025perception}. CoT makes intermediate computations explicit within autoregressive generation, allowing successive inferences to build on one another and progressively lead to a final conclusion~\citep{wei2022chain}. This formulation has significantly advanced multi-step problem solving, with notable progress in mathematical reasoning~\citep{lewkowycz2022solving} and code generation~\citep{jiang2024selfplanning}. Building on this capacity, recent VEP studies have adopted the same reasoning paradigm to construct intermediate world representations that capture temporal dynamics and interactions among entities~\citep{wang2026nep,su2026videocoe}. Echoing the role of internal models in human anticipation, these representations connect visual observations to plausible future developments by supporting inferences about subsequent state changes and their possible outcomes.

The native language-generation capabilities of MLLMs make textual reasoning chains a natural choice for constructing internal world representations in language space~\citep{wang2026nep,su2026videocoe} (\cref{fig:1}(a), left). This abstraction entails a trade-off between semantic generality and visual specificity. On the one hand, it distills shared event structure from diverse visual observations, while on the other, it can obscure fine-grained spatial relations, motion cues, and interactions needed to distinguish plausible futures. Another alternative, image-space approaches instead generate future frames as intermediate hypotheses~\citep{liu2026twiff} (\cref{fig:1}(a), right). By depicting spatial configurations and interactions directly, these hypotheses can make explicit the visual distinctions that linguistic abstraction may obscure, providing a richer basis for reasoning about possible futures. However, producing these frames typically involves combining autoregressive reasoning with diffusion- or flow-based image generation~\citep{ho2020denoising,deng2025bagel}, incurring the computational cost of synthesizing appearance details that may contribute little to event-level prediction. Together, these approaches expose a representational dilemma: how to preserve prediction-relevant visual information without the potential information loss of linguistic abstraction or the overhead of explicit visual synthesis.

Continuous latent space offers a promising way to reconcile these demands by representing internal states as self-generated embeddings, typically first aligned with target visual representations and later refined through gradient-based optimization~\citep{li2026lvr}. This medium would ideally combine the visual richness of image-space representations with the efficiency of autoregressive reasoning, yet recent diagnostic studies suggest that existing methods do not fully realize this potential~\citep{viveiros2026holding,guo2026beyond}. In several evaluated models, replacing generated latent states with uninformative substitutes leaves prediction accuracy largely unchanged, indicating limited reliance on the information these states encode. Our empirical analysis also validates a similar phenomenon in pioneering applications of this paradigm to VEP \citep{jiang2026futurel1}.

Recognizing these limitations, this paper aims to move beyond superficial compliance with latent-generation formats toward meaningful internal world modeling in latent space. Drawing on the complementary strengths of language and image spaces, we propose Accessible Latent World Modeling (ALWM), which introduces an asymmetric optimization objective that constrains essential semantic content while preserving representational flexibility. Specifically, alongside standard training objectives, ALWM trains the model to decode event descriptions solely from predicted latent states, requiring these states to serve a semantic role similar to that of the original video embeddings. Without direct access to the video during decoding, the model must recover the relevant event information from the latents themselves. This encourages the latents to carry meaningful semantic content, helping realize their potential as internal representations for predictive world modeling.

To realize this goal, we develop a three-stage training framework that progressively integrates latent prediction with semantic decoding (\cref{fig:1}(b)). In preparation, we train an independent compressor to provide compact visual targets and adapt the language model to generate continuous latent states autoregressively. Stage 1 establishes the model's ability to predict future states in latent space. Stage 2 focuses on semantic accessibility, teaching the model to recover event descriptions from latent states alone. Building on these capabilities, Stage 3 brings latent prediction and decoding together, enabling the model to generate meaningful internal representations and use them for subsequent reasoning. A corresponding data pipeline supports this progression by adapting training samples to the objectives of each stage. Finally, extensive experiments are conducted on two representative benchmarks, FutureBench~\citep{wang2026nep} and TwiFF-Bench~\citep{liu2026twiff}, with detailed analyses assessing ALWM's effectiveness and providing broader insights into latent-space modeling.

Collectively, our contributions are three-fold:
\begin{itemize}
    \item We identify a representational dilemma between linguistic abstraction and explicit visual synthesis of internal representations in VEP, and propose ALWM as a promising solution.

    \item We develop a three-stage training framework and an accompanying data pipeline that progressively establish latent alignment, latent-to-language decoding, and their joint use.

    \item Through systematic experiments on representative VEP benchmarks, we validate the effectiveness of ALWM and the design choices underlying each component, shedding light on a feasible pathway to meaningful latent-space world modeling.
\end{itemize}

The remainder of this paper is organized as follows. We begin by reviewing related work in \cref{sec:2}. Building on this background, \cref{sec:3} introduces ALWM and details its training framework and data construction pipeline. We then present experimental results and analyses of latent reasoning in \cref{sec:4}, before concluding the paper in \cref{sec:5}.

\section{Related Work}\label{sec:2}

\subsection{Video Event Prediction}\label{subsec:vep}

Research on video anticipation has progressed from forecasting actions to reasoning about broader event developments~\citep{stergiou2025abouttime}. Early work on human activity anticipation~\citep{koppula2016anticipating} modeled object affordances and temporal relations, while visual feature prediction~\citep{vondrick2016anticipating,xu2023dynamic} supported anticipation of actions and objects. VLEP~\citep{lei2020vlep} extended this direction to multimodal commonsense reasoning, combining video and dialogue to distinguish subsequent events. With the emergence of MLLMs, NEP~\citep{wang2026nep} established future-event descriptions as a training signal for temporal reasoning and introduced FutureBench to evaluate predictions beyond the observed context.

Building on this shift toward semantic prediction, recent methods explicitly structure the intermediate information available for reasoning. Video-CoE~\citep{su2026videocoe} organizes observed video content into historical event chains to ground subsequent predictions. TwiFF~\citep{liu2026twiff} incorporates anticipated visual developments through interleaved future-frame generation and textual reasoning. Future-L1~\citep{jiang2026futurel1} brings this interleaved formulation into continuous latent space, combining future-frame alignment with latent-aware reinforcement learning. This progression expands the focus from predicting the final outcome to learning intermediate representations capable of supporting anticipation.

\subsection{Latent Reasoning}\label{subsec:latent_reasoning}

The use of continuous intermediate states builds on efforts to separate reasoning computation from explicit language generation. Pause-token training~\citep{goyal2024pause} allocates additional computation before answer generation, while Coconut~\citep{hao2025coconut} propagates hidden states directly as subsequent input embeddings. Multimodal methods further introduce visual supervision to give these states concrete perceptual targets. LVR~\citep{li2026lvr} reconstructs query-relevant visual features through autoregressive latent prediction. ILVR~\citep{dong2026ilvr} extends the treatment of intermediate visual states through selective feature supervision from intermediate images, supporting interleaved visual and textual reasoning.

The availability of visual targets, however, does not by itself establish that the resulting latents influence subsequent predictions. Diagnostic studies~\citep{zhang2026cosine,guo2026beyond} distinguish feature alignment from functional reliance, showing that alignment quality and answer accuracy can conceal limited dependence on latent content. ReaLVR~\citep{xiao2026realvr} addresses this gap through visual-evidence supervision on the model's own generated latent trajectories. These findings motivate closer attention to the information preserved by latent computation and its role in reasoning. ALWM introduces a complementary requirement through context-isolated semantic decoding, supervising event-description recovery from latent states alone without access to the original video or its cached context.

\subsection{Latent World Models}\label{subsec:latent_world_models}

Learning internal states to support a specific predictive function is also a central concern of latent world modeling. In model-based control, PlaNet~\citep{hafner2019planet} learns latent dynamics for online planning, while DreamerV3~\citep{hafner2025dreamerv3} trains an actor-critic policy through imagined trajectories. Both use observation reconstruction to help shape their internal representations. MuZero~\citep{schrittwieser2020muzero} instead learns dynamics through predictions of rewards, values, and policies, demonstrating the utility of task-relevant latent models without observation reconstruction. These approaches illustrate different ways of determining the information an internal state should preserve for downstream use.

For learning from passive video, V-JEPA~\citep{bardes2024vjepa} predicts masked video features from visible context, using representation prediction as a self-supervised objective. V-JEPA~2~\citep{assran2025vjepa2} scales this approach and introduces action-conditioned post-training for robotic planning. This line of work supports predictive representation learning without requiring pixel-level synthesis. ALWM adopts this principle for event-level anticipation and adds an explicit connection to linguistic event semantics. Caption supervision shapes its compressed future targets, while latent-only decoding supervises semantic recovery. This design encourages predictive states to retain accessible event information while leaving their internal organization free to adapt to the task.

\begin{figure}[t]
    \centering
    \includegraphics[width=0.9\linewidth]{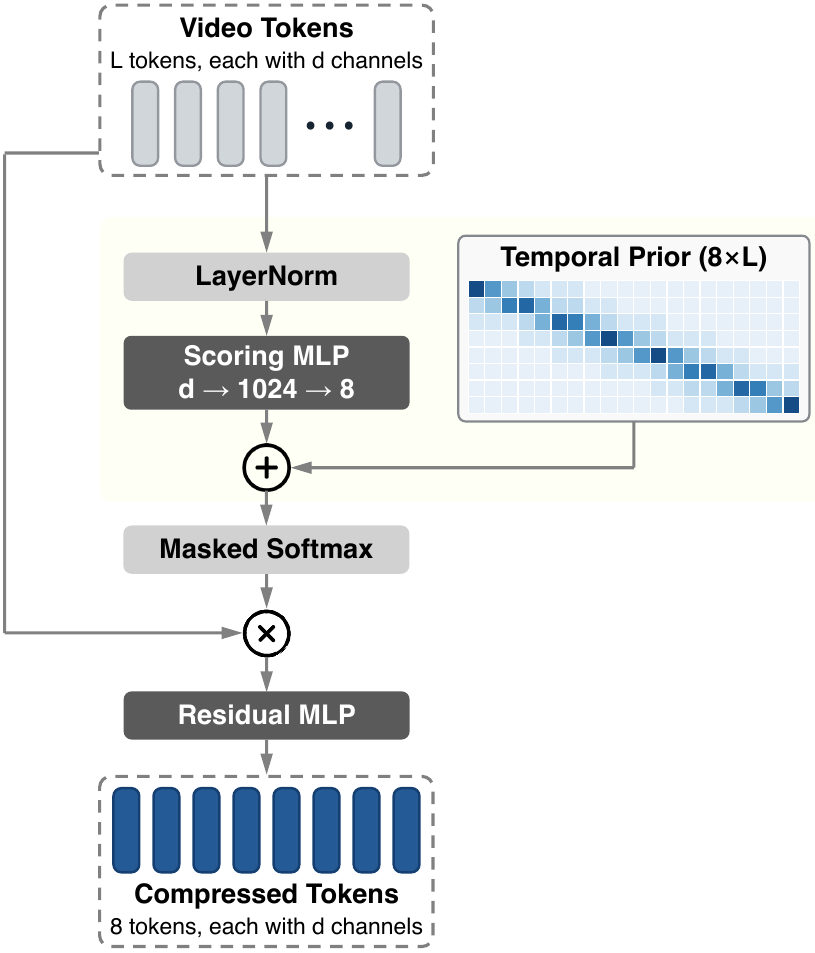}
    \caption{Architecture of the TokenLearner-style compressor used to supervise ALWM. It takes a variable-length sequence of video tokens from the vision encoder and produces a fixed-length sequence of compressed tokens, preserving the embedding dimension.}
    \label{fig:2}
    \vskip -0.1in
\end{figure}

\section{ALWM}\label{sec:3}

\subsection{Preliminaries}

Building on the preceding discussion, we first formalize the task and then elaborate on how ALWM is implemented. Given an observed video segment $V_{\mathrm{obs}}$, VEP aims to anticipate events in an unobserved future segment $V_{\mathrm{fut}}$, with the two segments typically separated by a temporal cutoff. Existing benchmarks commonly formulate this task as multiple-choice question answering~\citep{lei2020vlep,wang2026nep} or open-ended question answering~\citep{liu2026twiff}. A query $q$ specifies the aspect of the future to predict, such as ``What should be done next after picking up the asparagus?'', with the corresponding answer $a$ representing a semantic abstraction of the future events. At evaluation time, the model $\pi_\theta$ is required to predict $a$ from $V_{\mathrm{obs}}$ and $q$.

\begin{figure*}[t]
    \centering
    \includegraphics[width=\linewidth]{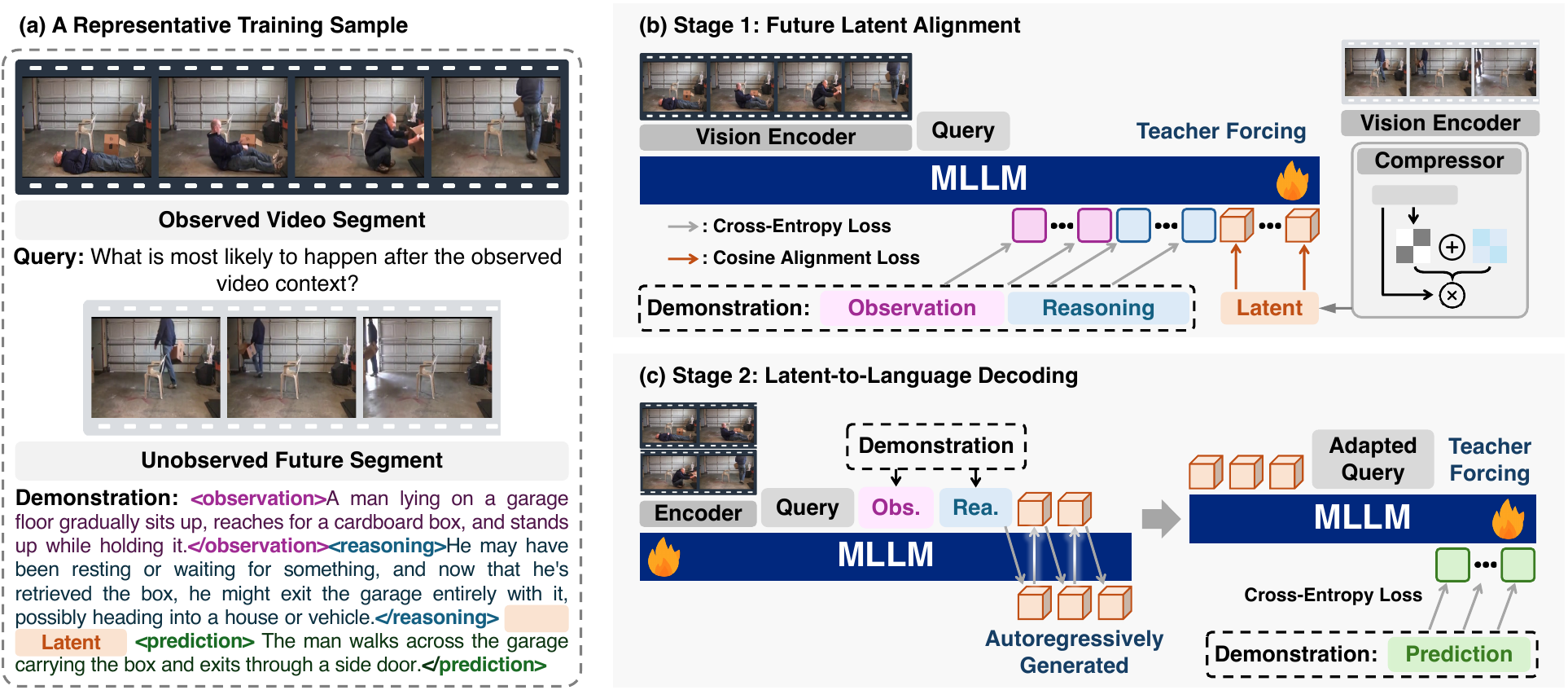}
    \caption{Illustration of the first two training stages. (a) Both stages share a training sample format that augments the original answer with a structured CoT demonstration. (b) Stage 1 uses cross-entropy loss to supervise observation and reasoning generation, alongside cosine alignment loss to learn future latent prediction under teacher forcing. (c) Stage 2 retains these objectives and additionally supervises future-event descriptions decoded from generated latents alone in a fresh context, encouraging the latents to encode meaningful event information and the model to use this information for prediction.}
    \label{fig:3}
    \vskip -0.1in
\end{figure*}

We instantiate $\pi_\theta$ as an MLLM that performs the task through autoregressive generation. Conditioned on $V_{\mathrm{obs}}$ and $q$, the model generates a response comprising a sequence of discrete tokens $R=[r_1,r_2,\cdots,r_n]$. Under greedy decoding, each token is selected as:
\begin{equation}
    r_i = \arg\max_{r\in\mathcal{V}}
    \pi_\theta\left(r \mid V_{\mathrm{obs}}, q, R_{<i}\right),
    \label{eq:text_autoregression}
\end{equation}
with $\mathcal{V}$ denoting the token vocabulary.

ALWM extends this process by introducing continuous latent states $z_i$ as variants of discrete tokens $r_i$ in $R$. At latent positions, $z_i\in\mathbb{R}^{d}$ takes the form of a continuous state, generated as:
\begin{equation}
    z_i = f_\theta\left(
        V_{\mathrm{obs}},q,R_{<i}
    \right).
    \label{eq:latent_autoregression}
\end{equation}
Here, $f_\theta$ returns the final-layer hidden state at the last position of the preceding mixed sequence, and $d$ denotes the model's hidden dimension. To control the transition between generation modes, we follow prior work by using a latent-start marker and a fixed block of $K=8$ latent placeholder positions. Once the marker is generated, the model bypasses vocabulary decoding and directly feeds each resulting hidden state back as the input embedding for the next step. After completing the latent steps, it resumes textual generation to produce the answer.

\subsection{Compressor}

A critical step remains before proceeding to the three-stage training framework depicted in \cref{fig:1}(b). In modern MLLMs, ViT-style vision encoders~\citep{dosovitskiy2021image} produce variable-length sequences of visual embeddings, which can complicate stable latent training and contain fine-grained details unnecessary for anticipation. To provide compact supervision for latent prediction, we employ a TokenLearner-style compressor $\mathcal{C}_{\phi}$~\citep{ryoo2021tokenlearner}, illustrated in \cref{fig:2}, to map these sequences into a fixed-size representation in $\mathbb{R}^{K\times d}$.

Given a video segment $V_{\mathrm{seq}}$, the visual encoder $\mathcal{E}_{\mathrm{v}}$ first extracts its video tokens. Layer normalization and a scoring MLP then assign content-dependent scores to each token for the $K$ output slots. We augment these scores with a distance-based temporal prior, analogous to the positional bias in ALiBi~\citep{press2022train}, to encourage the output slots to cover different temporal regions. Masked softmax converts the scores into pooling weights over valid tokens. Weighted aggregation of the original embeddings, followed by residual MLP refinement, produces the compressed representation $\mathcal{C}_{\phi}(\mathcal{E}_{\mathrm{v}}(V_{\mathrm{seq}}))\in\mathbb{R}^{K\times d}$.

To optimize the compressor, we use data from $\mathcal{D}_{1}=\{(V_i,R_i^{*})\}_{i=1}^{N_{1}}$, pairing each video segment $V_i$ with a reference caption $R_i^{*}$ describing its events. During optimization, the vision encoder and LLM are kept frozen, and the model $\pi_\theta$ is prompted to mimic the demonstrations from $\mathcal{D}_{1}$ conditioned only on the compressed tokens under the following cross-entropy objective:
\begin{equation}
\begin{aligned}
    \mathcal{L}_{\mathrm{c}}(\phi)
    &=
    -\mathbb{E}_{\mathcal{D}_{1}}
    \Bigl[
    \mathbb{E}_t
    \bigl[
    \log \pi_{\theta}\bigl(
        r_{i,t}^{*} \mid {}\\
    &\qquad\quad
        \mathcal{C}_{\phi}(\mathcal{E}_{\mathrm{v}}(V_i)),
        R_{i,<t}^{*}
    \bigr)
    \bigr]
    \Bigr].
\end{aligned}
\label{eq:compressor_training}
\end{equation}
Here, $\mathbb{E}_{\mathcal{D}_{1}}$ denotes the expectation over $\mathcal{D}_{1}$, and similar for $\mathbb{E}_t$. The compressor is thereby encouraged to distill essential event-related semantics into $K$ compressed tokens while preserving their recoverability through the original LLM backbone.

\begin{figure*}[t]
    \centering
    \includegraphics[width=\linewidth]{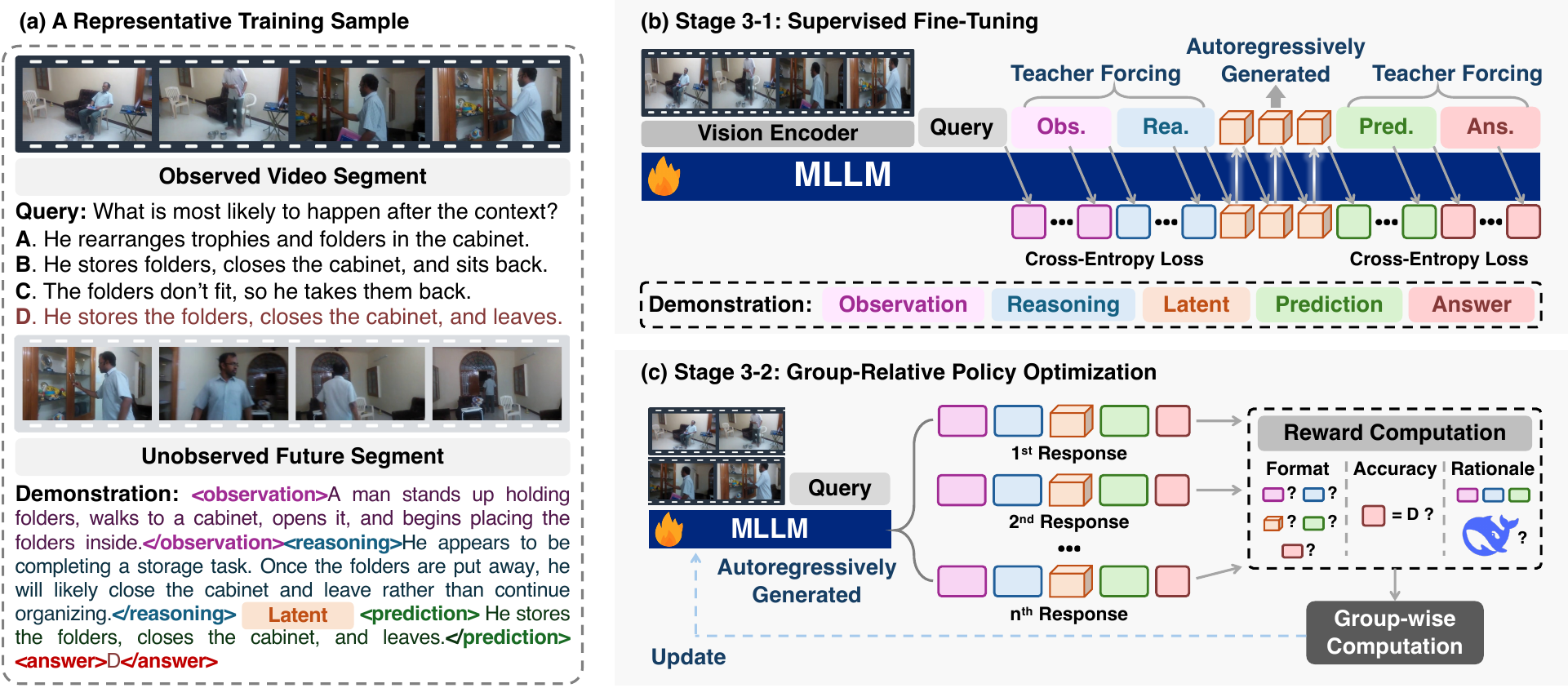}
    \caption{Illustration of the third training stage. (a) Multiple-choice training samples are augmented with structured reasoning demonstrations. (b) Stage 3-1 uses cross-entropy loss to supervise observation, reasoning, prediction, and answer generation under teacher forcing, with continuous latent states generated autoregressively. (c) Stage 3-2 samples multiple responses for each observed context and query, evaluates them using format, accuracy, and rationale rewards, and updates the model through Group Relative Policy Optimization (GRPO)~\citep{shao2024deepseekmath}.}
    \label{fig:4}
    \vskip -0.1in
\end{figure*}

\subsection{Future Latent Alignment}

Next, we teach the model to generate continuous latent states by initializing their representations through alignment with compressed tokens from future video segments. We first augment the training data with structured reasoning demonstrations, whose details are elaborated in the later \cref{sec:3-6}. The resulting training samples are illustrated in \cref{fig:3}(a), and the dataset is denoted by $\mathcal{D}_{2}=\{(V_{\mathrm{obs}}^i,q_i,V_{\mathrm{fut}}^i,R_i^{*})\}_{i=1}^{N_{2}}$. Each demonstration takes the form $R^{*}=[R_{\mathrm{obs}}^{*},R_{\mathrm{rea}}^{*},R_{\mathrm{pred}}^{*}]$, comprising descriptions of the observed events, reasoning about their possible progression, and predictions of future events. These components are delimited by \texttt{<observation>}, \texttt{<reasoning>}, and \texttt{<prediction>} tag pairs, respectively. We omit the sample index $i$ for simplicity.

The model $\pi_\theta$ is subsequently tasked with learning the textual prefix ($R^{*}_{\mathrm{pre}}=[R_{\mathrm{obs}}^{*},R_{\mathrm{rea}}^{*}]$) and the latent states through teacher forcing. We apply a cross-entropy objective for the text:
\begin{equation}
\begin{aligned}
    \mathcal{L}^{\mathrm{text}}_{s_1}(\theta)
    &=
    -\mathbb{E}_{\mathcal{D}_{2}}
    \Bigl[
    \mathbb{E}_{t}
    \bigl[
    \log \pi_{\theta}\bigl(
        r_{t}^{*} \mid {}\\
    &\qquad\quad
        V_{\mathrm{obs}},q,
        R_{\mathrm{pre},<t}^{*}
    \bigr)
    \bigr]
    \Bigr].
\end{aligned}
\label{eq:stage1_text}
\end{equation}
For latent supervision, the frozen compressor processes the future segment $V_{\mathrm{fut}}$ to produce target latents $\mathcal{Z}^*=\mathcal{C}_{\phi}(\mathcal{E}_{\mathrm{v}}(V_{\mathrm{fut}}))=[z^*_1,\cdots,z^*_K]$, and the model is encouraged to align each predicted latent $z_t=f_\theta(V_{\mathrm{obs}},q,R_{\mathrm{pre}}^{*},z_{<t}^{*})$ with its corresponding target $z^*_t$ under the following cosine objective:
\begin{equation}
\begin{aligned}
    \mathcal{L}^{\mathrm{latent}}_{s_1}(\theta)
    &=
    -\mathbb{E}_{\mathcal{D}_{2}}
    \Bigl[
    \mathbb{E}_{t}
    \bigl[
    \frac{
        {z_t^{*}}^{\top}\cdot z_t
    }{
        \|z_t^{*}\|_2 \cdot
        \|z_t\|_2
    }
    \bigr]
    \Bigr].
\end{aligned}
\label{eq:stage1_latent}
\end{equation}

\Cref{eq:stage1_text,eq:stage1_latent} operate simultaneously
on each demonstration, as illustrated in \cref{fig:3}(b), equipping the model with the elementary ability to build internal representations in latent space.

\subsection{Latent-to-Language Decoding}

Advancing from latent generation to meaningful latent-conditioned reasoning requires two complementary capabilities: encoding the information most useful for downstream reasoning into latent states and learning to genuinely rely on these states for reasoning. These are precisely the two objectives of this training stage. We pursue them by requiring the model to generate latent states autoregressively and training it to decode the reference prediction from these states alone. This process is illustrated in \cref{fig:3}(c).

Specifically, given the observed segment, query, and reference textual prefix, the model generates a latent sequence $\mathcal{Z}=[z_1,\ldots,z_K]$:
\begin{equation}
    z_k = f_{\theta}\!\left(
        V_{\mathrm{obs}},q,R_{\mathrm{pre}}^{*},z_{<k}
    \right), \quad k=1,\ldots,K.
    \label{eq:stage2_latent_generation}
\end{equation}
Unlike the teacher-forced latent inputs in Stage 1, each latent step now conditions on the previously generated states. We then place $\mathcal{Z}$ in a fresh decoding context, where the model is trained to reconstruct $R_{\mathrm{pred}}^{*}$ under the following cross-entropy objective:
\begin{equation}
\begin{aligned}
    \mathcal{L}_{s_2}(\theta)
    &=
    -\mathbb{E}_{\mathcal{D}_{2}}
    \Bigl[
    \mathbb{E}_{t}
    \bigl[
    \log \pi_{\theta}\bigl(
        r_{\mathrm{pred},t}^{*} \mid {}\\
    &\qquad\quad
        \mathcal{Z},q',
        R_{\mathrm{pred},<t}^{*}
    \bigr)
    \bigr]
    \Bigr],
\end{aligned}
\label{eq:stage2_decoding}
\end{equation}
with $q'$ denoting an adapted query requesting a description of the anticipated events. A notable design choice here is that we preserve gradient flow through autoregressive latent generation, so that the generation and use of these states are optimized jointly. This objective is applied alongside the text and alignment losses from Stage 1, while the vision encoder and compressor remain frozen.

\subsection{Joint Prediction and Decoding}

Following pioneers in latent reasoning~\citep{li2026lvr,jiang2026futurel1}, we conclude with end-to-end training that restores access to the preceding textual context, enabling more expressive reasoning and closer alignment with the downstream task. As illustrated in \cref{fig:4}, this stage comprises supervised fine-tuning (SFT) followed by Group Relative Policy Optimization (GRPO)~\citep{shao2024deepseekmath}, with a slightly different data configuration.

\subsubsection{SFT}

The SFT data follow a format similar to $\mathcal{D}_{2}$ and are denoted by $\mathcal{D}_{3}=\{(V_{\mathrm{obs}}^i,q_i,R_i^{*})\}_{i=1}^{N_{3}}$. The query $q$ is adapted to a multiple-choice format, and each demonstration is extended to $R^{*}=[R_{\mathrm{obs}}^{*},R_{\mathrm{rea}}^{*},R_{\mathrm{pred}}^{*},R_{\mathrm{ans}}^{*}]$, with $R_{\mathrm{ans}}^{*}$ specifying the correct option, where the index $i$ is omitted.

The model learns to reproduce the textual components of each demonstration under teacher forcing while generating the latent states autoregressively. Denoting the textual suffix by $R_{\mathrm{post}}^{*}=[R_{\mathrm{pred}}^{*},R_{\mathrm{ans}}^{*}]$, we sum the cross-entropy losses before and after the latent block:
\begin{equation}
\begin{aligned}
    \mathcal{L}^{\mathrm{SFT}}_{s_3}(\theta)
    &=
    -\mathbb{E}_{\mathcal{D}_{3}}
    \Bigl[
    \mathbb{E}_{t}
    \bigl[
    \log \pi_{\theta}\bigl(
        r_{\mathrm{pre},t}^{*} \mid {}\\
    &\qquad
        V_{\mathrm{obs}},q,R_{\mathrm{pre},<t}^{*}
    \bigr)
    \bigr] \\
    &\qquad+
    \mathbb{E}_{t}
    \bigl[
    \log \pi_{\theta}\bigl(
        r_{\mathrm{post},t}^{*} \mid {}\\
    &\qquad
        V_{\mathrm{obs}},q,R_{\mathrm{pre}}^{*},
        \mathcal{Z},R_{\mathrm{post},<t}^{*}
    \bigr)
    \bigr]
    \Bigr].
\end{aligned}
\label{eq:stage3_sft}
\end{equation}

\subsubsection{GRPO}

\begin{figure*}[!t]
    \centering
    \includegraphics[width=\linewidth]{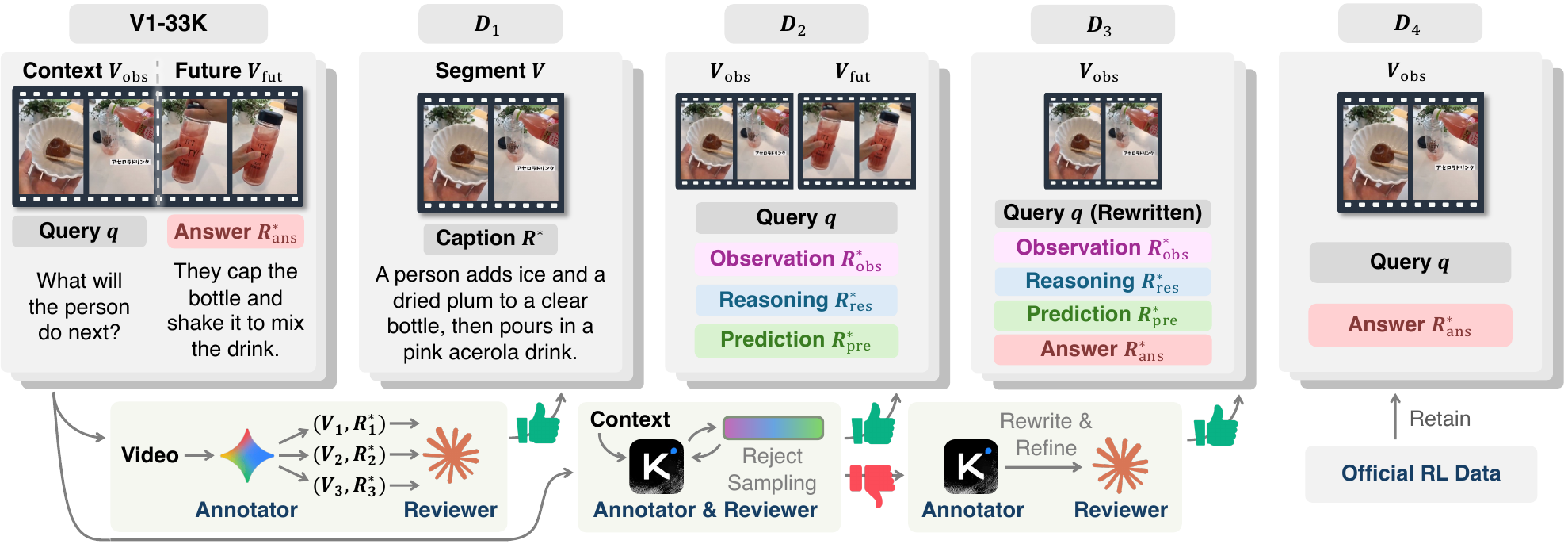}
    \caption{Overview of our data construction pipeline. Starting from V1-33K \citep{wang2026nep}, Gemini 3.1 Pro~\citep{google2026gemini31} segments videos and generates captions, followed by Claude Sonnet 5~\citep{anthropic2026sonnet5} review to construct $\mathcal{D}_1$. Kimi K2.5~\citep{kimi2026k25} generates structured reasoning demonstrations from observed contexts and reviews them against the actual futures, retaining qualified samples for $\mathcal{D}_2$. Samples with accurate observations but unsuccessful predictions are rewritten by Kimi into multiple-choice examples and reviewed by Claude to form $\mathcal{D}_3$. Finally, $\mathcal{D}_4$ retains the official RL questions and answers from V1-33K for GRPO.}
    \vskip -0.1in
    \label{fig:5}
\end{figure*}

As GRPO does not require the reasoning demonstration, the corresponding dataset can be viewed as a simple version of $\mathcal{D}_{3}$: $\mathcal{D}_{4}=\{(V_{\mathrm{obs}}^i,q_i,R_{\mathrm{ans},i}^{*})\}_{i=1}^{N_{4}}$. For each input $(V_{\mathrm{obs}},q)$, the model samples a group of $G$ responses $\{R_g\}_{g=1}^{G}$ using a rollout policy $\pi_{\mathrm{old}}$, which is essentially an earlier snapshot of the model.

We reward each rollout from three perspectives. First, a format reward $\mathcal{R}_{\mathrm{fmt}}$ checks the output structure, followed by an accuracy reward $\mathcal{R}_{\mathrm{acc}}$ and a rationale reward $\mathcal{R}_{\mathrm{rat}}$ that verify correctness and reasoning quality. Specifically, the format reward checks the required tag pairs and continuous latent structure, with format compliance serving as a prerequisite for the other two rewards. The accuracy reward uses a straightforward exact-match criterion, comparing the content enclosed by the \texttt{<answer>} tag pair with $R_{\mathrm{ans}}^{*}$. The rationale reward adopts an LLM-as-judge approach, using DeepSeek-V4-Flash~\citep{deepseek2026v4} to assess the reasoning chain's logical coherence and its discriminative support for the selected answer, thereby preventing format-driven reward hacking~\citep{zhang2025lists}. The final reward $\mathcal{R}(R_g)$ is the sum of these three components.

The group-wise advantage $A_g$ of each response is subsequently computed as $A_g=(\mathcal{R}(R_g)-\text{mean}(\mathcal{R}))/\text{std}(\mathcal{R})$, and the model is updated under a PPO-style objective~\citep{schulman2017proximal}:
\begin{equation}
\begin{aligned}
    \mathcal{L}^{\mathrm{GRPO}}_{s_3}(\theta)
    &=
    -\mathbb{E}_{\mathcal{D}_{4}}
    \Biggl[
    \mathbb{E}_{\{R_g\}_{g=1}^{G}\sim\pi_{\mathrm{old}}}
    \Bigl[
    \mathbb{E}_{g}
    {}\\
    &\quad
    \mathbb{E}_{t\notin\mathcal{I}_{g}^{\mathrm{lat}}}
    \bigl[
    \min\bigl(
        \rho_{g,t}(\theta)A_g,
    {}\\
    &\qquad
        \operatorname{clip}\left(
            \rho_{g,t}(\theta),1-\epsilon,1+\epsilon
        \right)A_g
    \bigr)
    {}\\
    &\quad
    -\beta\,\mathbb{D}_{\mathrm{KL}}\left(
        \pi_{\theta}\,\|\,\pi_{\mathrm{ref}}
    \right)
    \bigr]
    \Bigr]
    \Biggr],
\end{aligned}
\label{eq:stage3_grpo}
\end{equation}
with the token-level importance ratio defined as:
\begin{equation}
    \rho_{g,t}(\theta)
    =
    \frac{
        \pi_{\theta}(r_{g,t}\mid V_{\mathrm{obs}},q,R_{g,<t})
    }{
        \pi_{\mathrm{old}}(r_{g,t}\mid V_{\mathrm{obs}},q,R_{g,<t})
    }.
    \label{eq:grpo_ratio}
\end{equation}
Here, $\mathcal{I}_{g}^{\mathrm{lat}}$ denotes the latent positions in $R_g$. We adopt a loss-masking strategy analogous to those used in agentic RL~\citep{zheng2026deepeyes,wu2026echo}, excluding continuous latent positions from loss computation to facilitate training stability. KL regularization limits deviation from a trusted region around the reference policy $\pi_{\mathrm{ref}}$. Ultimately, we obtain ALWM, which integrates latent prediction and decoding into a unified, end-to-end reasoning process.

\subsection{Data Pipeline}\label{sec:3-6}
\begin{table*}[!t]
    \centering
    \caption{
        Statistics and components of the datasets used during training.
        OEQ and MCQ denote open-ended questions and multiple-choice
        questions, respectively.
        For $\mathcal{D}_1$, video segments are not assigned
        roles, and each response is a caption.
    }
    \vskip -0.04in
    \label{tab:data_pipeline}

    \small
    \setlength{\tabcolsep}{7pt}
    \renewcommand{\arraystretch}{1.2}

    \resizebox{0.86\textwidth}{!}{%
    \begin{tabular}{lcc*{8}{c}}
        \toprule
        \multirow{2}{*}{\textbf{Dataset}}
        & \multirow{2}{*}{\textbf{Size}}
        & \multirow{2}{*}{\textbf{Source}}
        & \multicolumn{2}{c}{\textbf{Video}}
        & \multicolumn{2}{c}{\textbf{Query}}
        & \multicolumn{4}{c}{\textbf{Response}} \\
        \cmidrule(lr){4-5}
        \cmidrule(lr){6-7}
        \cmidrule(lr){8-11}
        & &
        & Obs. & Fut.
        & OEQ & MCQ
        & $R_{\mathrm{obs}}^{*}$
        & $R_{\mathrm{rea}}^{*}$
        & $R_{\mathrm{pred}}^{*}$
        & $R_{\mathrm{ans}}^{*}$ \\
        \midrule

        \rowcolor{tablegroup}
        V1-33K
        & 33,206
        & \citep{wang2026nep}
        & $\checkmark$ & $\checkmark$
        & $\checkmark$ &
        & & & & $\checkmark$ \\

        $\mathcal{D}_1$
        & 42,673
        & V1-33K
        & \multicolumn{2}{c}{Unpartitioned}
        & &
        & \multicolumn{4}{c}{Caption $R^{*}$} \\

        $\mathcal{D}_2$
        & 15,290
        & V1-33K
        & $\checkmark$ & $\checkmark$
        & $\checkmark$ &
        & $\checkmark$ & $\checkmark$ & $\checkmark$ & \\

        $\mathcal{D}_3$
        & 2,885
        & $\text{V1-33K}\setminus\mathcal{D}_2$
        & $\checkmark$ &
        & & $\checkmark$
        & $\checkmark$ & $\checkmark$
        & $\checkmark$ & $\checkmark$ \\

        $\mathcal{D}_4$
        & 2,000
        & \citep{wang2026nep}
        & $\checkmark$ &
        & & $\checkmark$
        & & & & $\checkmark$ \\

        \bottomrule
    \end{tabular}%
    }
    \vskip -0.1in
\end{table*}

\begin{table*}[t]
    \centering
    \caption{
        Accuracy comparison on FutureBench~\citep{wang2026nep}.
        Bold, underline, and wavy underline indicate the highest,
        second-highest, and third-highest reported values in each
        column, respectively.
    }
    \label{tab:futurebench}
    \vskip -0.04in
    \small
    \setlength{\tabcolsep}{6pt}
    \renewcommand{\arraystretch}{1.12}

    \resizebox{0.92\textwidth}{!}{%
    \begin{tabular}{@{}lcc*{5}{c}@{}}
        \toprule
        \multirow{2}{*}{\textbf{Model}}
        & \multirow{2}{*}{\textbf{Size}}
        & \multirow{2}{*}{\textbf{Method}}
        & \multicolumn{5}{c}{\textbf{FutureBench (\%)}} \\
        \cmidrule(lr){4-8}
        & & & 1-Hop & 2-Hop & 3-Hop & Interp. & Overall \\
        \midrule

        \rowcolor{tablegroup}
        \multicolumn{8}{c}{General-Purpose Open-Source Models} \\

        GLM-4.1V~\citep{team2025glm4v}
        & 9B & Zero-Shot
        & 29.9 & 41.9 & 52.2 & 47.3 & 44.4 \\

        LLaVA-NeXT-Video~\citep{zhang2024llavanextvideo}
        & 7B & Zero-Shot
        & 48.8 & 49.3 & 40.0 & 44.4 & 45.2 \\

        MiMo-VL~\citep{xiaomi2025mimovl}
        & 7B & Zero-Shot
        & 59.0 & 59.6 & 50.5 & 43.8 & 50.5 \\

        InternVL3~\citep{zhu2025internvl3}
        & 8B & Zero-Shot
        & 54.3 & 58.0 & 63.2 & 54.4 & 56.7 \\

        Qwen2.5-VL-Instruct~\citep{bai2025qwen25vl}
        & 7B & Zero-Shot
        & 57.2 & 57.0 & 50.2 & 50.7 & 52.9 \\

        Qwen2.5-VL-Instruct~\citep{bai2025qwen25vl}
        & 72B & Zero-Shot
        & 55.5 & 68.4 & 63.7 & 53.2 & 58.3 \\

        \rowcolor{tablegroup}
        \multicolumn{8}{c}{Proprietary Models} \\

        GPT-4o~\citep{openai2024gpt4o}
        & -- & Zero-Shot
        & 61.9 & 61.7 & \uwave{72.1} & 51.6 & 59.0 \\

        GPT-5~\citep{singh2025gpt5}
        & -- & Zero-Shot
        & 59.6 & 57.3 & 62.6 & 55.6 & 57.9 \\

        \rowcolor{tablegroup}
        \multicolumn{8}{c}{Language-Space Reasoning Models} \\

        Video-RFT~\citep{wang2025videorft}
        & 7B & SFT + RL
        & 62.4 & 53.9 & 50.7 & 53.8 & 54.6 \\

        Video-R1~\citep{feng2025videor1}
        & 7B & SFT + RL
        & 67.6 & 65.3 & 61.2 & 61.8 & 63.3 \\

        VideoAuto-R1~\citep{liu2026videoautor1}
        & 8B & SFT + RL
        & 63.6 & 69.4 & 67.7 & 59.3 & 63.4 \\

        Video-o3~\citep{zeng2026videoo3}
        & 7B & SFT + RL
        & 68.2 & 73.6 & 63.2 & 69.7 & 68.9 \\

        NEP~\citep{wang2026nep}
        & 7B & SFT + RL
        & 66.2 & 69.9 & 63.7 & 68.1 & 67.3 \\

        Video-CoE~\citep{su2026videocoe}
        & 7B & SFT + RL
        & \uwave{80.9} & \uwave{83.9} & 71.6
        & \uwave{71.4} & \uwave{75.0} \\

        \rowcolor{tablegroup}
        \multicolumn{8}{c}{Latent-Space Reasoning Models} \\

        LVR~\citep{li2026lvr}
        & 7B & SFT + RL
        & 22.5 & 26.4 & 22.9 & 17.6 & $21.0^{\dagger}$ \\

        Monet~\citep{wang2026monet}
        & 7B & SFT + RL
        & 46.8 & 47.2 & 45.3 & 49.7 & 47.9 \\

        SwimBird~\citep{tong2026swimbird}
        & 8B & SFT
        & 59.0 & 66.8 & 64.7 & 61.8 & 62.8 \\

        Future-L1~\citep{jiang2026futurel1}
        & 8B & SFT + RL
        & \underline{83.2} & \underline{86.5}
        & \underline{86.6} & \underline{85.1}
        & \underline{85.4} \\

        \rowcolor{tableours}
        \textbf{ALWM (Ours)}
        & \textbf{8B} & \textbf{SFT + RL}
        & \textbf{88.44} & \textbf{92.75}
        & \textbf{88.56} & \textbf{86.91}
        & \textbf{88.54} \\

        \bottomrule
    \end{tabular}%
    }
    \vskip -0.1in
\end{table*}

Data constitute the foundation of the training framework, and we describe their construction in this section. Following prior work~\citep{wang2026nep}, we use V1-33K as our source dataset. It contains 33,206 videos with annotated boundaries separating observed contexts from future segments, together with answers describing future events. Our pilot experiments and manual review identify inaccuracies in some temporal boundaries and event descriptions. To address these issues, we leverage advances in the visual perceptual capabilities of MLLMs~\citep{yin2024survey,zhang2024mmllms} to reannotate and curate the data for more reliable supervision, with the pipeline overview depicted in \cref{fig:5}.

To balance annotation quality, cost, and efficiency, our pipeline employs three API-accessed MLLMs: Gemini 3.1 Pro~\citep{google2026gemini31}, Claude Sonnet 5~\citep{anthropic2026sonnet5}, and Kimi K2.5~\citep{kimi2026k25}, hereafter referred to as Gemini, Claude, and Kimi, respectively. To construct $\mathcal{D}_1$, Gemini segments the source videos into events and generates corresponding captions. Claude then scores and reviews each segment-caption pair, retaining accepted or corrected annotations after filtering and validation. This process yields 42,673 high-quality training samples for the compressor.

$\mathcal{D}_2$ is likewise constructed directly from V1-33K through rejection sampling. To avoid leaking future information into reasoning generation, Kimi first generates an observation description and two candidate reasoning and prediction paths from the observed context alone. The actual future is introduced only during a separate review pass for candidate scoring and future-event summarization. Quality filtering yields 15,290 demonstrations, each combining the accepted observation, selected reasoning, and the resulting future-event summary.

For $\mathcal{D}_3$, we revisit samples with accepted observations but rejected predictions from $\mathcal{D}_2$ construction. Kimi revises their reasoning and predictions using the actual future segments and constructs four-option multiple-choice questions. Claude reviews answerability from the observed context and consistency with the actual future, yielding 2,885 qualified training samples. Finally, $\mathcal{D}_4$ directly retains the 2,000 official RL training examples released with V1-33K given its balanced quality and difficulty. Statistics and attributes of these datasets are collectively organized in \cref{tab:data_pipeline}.

\section{Experiments}\label{sec:4}

\subsection{Preparations}
To instantiate ALWM, we initialize the backbone with Qwen3-VL-8B-Instruct~\citep{bai2025qwen3vl} and use $K=8$ continuous latent states throughout. We first train the compressor for one epoch with a learning rate of $2\times10^{-4}$ and a batch size of 16, keeping the vision encoder and LLM frozen. Stage 1 trains the LLM for 2,500 updates with an effective batch size of 2 and a peak learning rate of $1\times10^{-5}$. Stage 2 continues for another 6,000 updates under the same optimizer and learning-rate schedule. In Stage 3, SFT runs for 1 epoch with a peak learning rate of $2\times10^{-6}$, retaining the effective batch size of 2 and incorporating 20\% Stage 2 replay. Subsequent GRPO also runs for 1 epoch, uses a peak learning rate of $1\times10^{-6}$, four prompts per batch, eight rollouts per prompt, and a KL coefficient of $0.04$.

\begin{table*}[t]
    \centering
    \caption{
        Evaluation results on TwiFF-Bench~\citep{liu2026twiff}.
        Answer correctness and reasoning quality are scored
        on a scale of 0--5.
        ``AVG'' denotes their arithmetic mean.
    }
    \label{tab:twiffbench}
    \vskip -0.04in
    \small
    \setlength{\tabcolsep}{8pt}
    \renewcommand{\arraystretch}{1.12}

    \resizebox{0.82\textwidth}{!}{%
    \begin{tabular}{lccccc}
        \toprule
        \multirow{2}{*}{\textbf{Model}}
        & \multirow{2}{*}{\textbf{Size}}
        & \multirow{2}{*}{\textbf{Method}}
        & \multicolumn{3}{c}{\textbf{TwiFF-Bench}} \\
        \cmidrule(lr){4-6}
        & & & Answer & Reasoning & AVG \\
        \midrule

        \rowcolor{tablegroup}
        \multicolumn{6}{c}{General-Purpose Open-Source Models} \\

        Qwen2.5-VL~\citep{bai2025qwen25vl}
        & 7B & Zero-Shot
        & 1.63 & 2.46 & 2.05 \\

        InternVL3.5~\citep{wang2025internvl35}
        & 8B & Zero-Shot
        & \uwave{1.85} & 2.35 & 2.10 \\

        Qwen3-VL-Instruct~\citep{bai2025qwen3vl}
        & 8B & Zero-Shot
        & 1.70 & \underline{2.90} & \uwave{2.30} \\

        \rowcolor{tablegroup}
        \multicolumn{6}{c}{
            Image-Space Reasoning Models
        } \\

        DeepEyes~\citep{zheng2026deepeyes}
        & 7B & RL
        & \underline{2.20} & \uwave{2.54}
        & \underline{2.37} \\

        Janus-Pro~\citep{chen2025januspro}
        & 7B & Zero-Shot
        & 1.04 & 2.04 & 1.54 \\

        BAGEL~\citep{deng2025bagel}
        & 7B & Zero-Shot
        & \uwave{1.85} & 2.29 & 2.07 \\

        Zebra-CoT~\citep{li2026zebracot}
        & 7B & SFT
        & 1.41 & 2.27 & 1.84 \\

        ThinkMorph~\citep{gu2026thinkmorph}
        & 7B & SFT
        & 1.43 & 2.21 & 1.82 \\

        \rowcolor{tablegroup}
        \multicolumn{6}{c}{Latent-Space Reasoning Models} \\

        \rowcolor{tableours}
        \textbf{ALWM (Ours)}
        & \textbf{8B}
        & \textbf{SFT + RL}
        & \textbf{2.31}
        & \textbf{3.26}
        & \textbf{2.79} \\

        \bottomrule
    \end{tabular}%
    }
    \vskip -0.1in
\end{table*}

For evaluation, we use FutureBench~\citep{wang2026nep} and TwiFF-Bench~\citep{liu2026twiff}. FutureBench contains 1,056 multiple-choice questions sourced from social media and public video datasets. It covers 1-, 2-, and 3-hop extrapolation, following the training formulation, and interpolation, probing generalization by requiring models to infer missing events between provided anchors. Accuracy is measured by checking whether the selected option matches the ground-truth answer. TwiFF-Bench comprises 1,078 open-ended questions curated from the test split of Panda-70M~\citep{chen2024panda70m}, spanning instructional, predictive, and camera-motion tasks. We adopt an LLM-as-judge protocol to score reasoning quality and answer correctness.

\subsection{Main Comparison}

\subsubsection{Comparison on FutureBench}

\Cref{tab:futurebench} compares ALWM with representative state-of-the-art open-source models, proprietary models, language-space reasoning models, and latent-space reasoning models on FutureBench. General-purpose open-source and proprietary models achieve relatively modest results, while the strongest language- and latent-space reasoning models perform substantially better. This contrast highlights the reasoning-intensive nature of VEP: anticipating unobserved events requires reasoning about temporal dependencies and possible state transitions beyond recognizing visible objects and actions. The strong results of models trained with SFT and RL further underscore the value of task-oriented post-training in adapting general capabilities to anticipatory reasoning.

ALWM achieves an overall accuracy of 88.54\%. It performs strongly on the 1-, 2-, and 3-hop extrapolation settings aligned with the context-to-future prediction formulation used in training, and extends this advantage to interpolation, achieving 86.91\% compared with 85.1\% for Future-L1. This consistency indicates that the learned capabilities apply across different prediction formulations. Together, these results establish ALWM's clear advantage across the evaluated settings and support the effectiveness of our training framework.

Notably, Future-L1, another approach that adapts continuous latent reasoning to VEP, is the strongest competing method. The leading performance of these two approaches highlights the promise of latent-space representations for anticipatory reasoning. ALWM advances this direction by explicitly supervising the event semantics recoverable from generated latent states, connecting latent prediction with their subsequent use in reasoning. Its additional gains underscore the importance of requiring latent states to be both semantically meaningful and usable for prediction, beyond merely introducing continuous states into the reasoning process.

\begin{table*}[t]
    \centering
    \caption{
        Comparison of language-space and latent-space reasoning
        under comparable data recipes. Each ``+'' denotes the addition of the listed training stages to the baseline.
    }
    \label{tab:reasoning_space}
    \vskip -0.04in
    \small
    \setlength{\tabcolsep}{9pt}
    \renewcommand{\arraystretch}{1.15}

    \resizebox{0.94\textwidth}{!}{%
    \begin{tabular}{lcccccc}
        \toprule
        \multirow{2}{*}{\textbf{Model}}
        & \multirow{2}{*}{\textbf{Latent}}
        & \multicolumn{5}{c}{\textbf{FutureBench (\%)}} \\
        \cmidrule(lr){3-7}
        & & 1-Hop & 2-Hop & 3-Hop & Interp. & Overall \\
        \midrule

        \rowcolor{tablegroup}
        \multicolumn{7}{c}{Language-Space Reasoning Models} \\

        Baseline (Qwen3-VL-Instruct)
        &
        & 52.02 & 57.51 & 54.73 & 54.60 & 54.73 \\

        \quad + Step3-SFT
        &
        & 53.76 & 58.55 & 56.22 & 61.35 & 58.62 \\

        \quad + Step3-SFT\&RL
        &
        & \underline{78.61}
        & \underline{82.38}
        & \underline{85.57}
        & \underline{83.23}
        & \underline{82.77} \\

        \quad + Step3-RL
        &
        & \uwave{68.21}
        & \uwave{75.65}
        & \uwave{69.65}
        & \uwave{73.42}
        & \uwave{72.25} \\

        \rowcolor{tablegroup}
        \multicolumn{7}{c}{Latent-Space Reasoning Models} \\

        \quad + Step-1\&2+Step3-SFT (ALWM w/o RL)
        & $\checkmark$
        & 58.38 & 60.10 & 57.71 & 55.01 & 57.01 \\

        \rowcolor{tableours}
        \quad + Step-1\&2\&3 (ALWM)
        & $\checkmark$
        & \textbf{88.44}
        & \textbf{92.75}
        & \textbf{88.56}
        & \textbf{86.91}
        & \textbf{88.54} \\

        \bottomrule
    \end{tabular}%
    }
    \vskip -0.1in
\end{table*}

\subsubsection{Comparison on TwiFF-Bench}

\begin{figure*}[!t]
    \centering
    \includegraphics[width=0.96\linewidth]{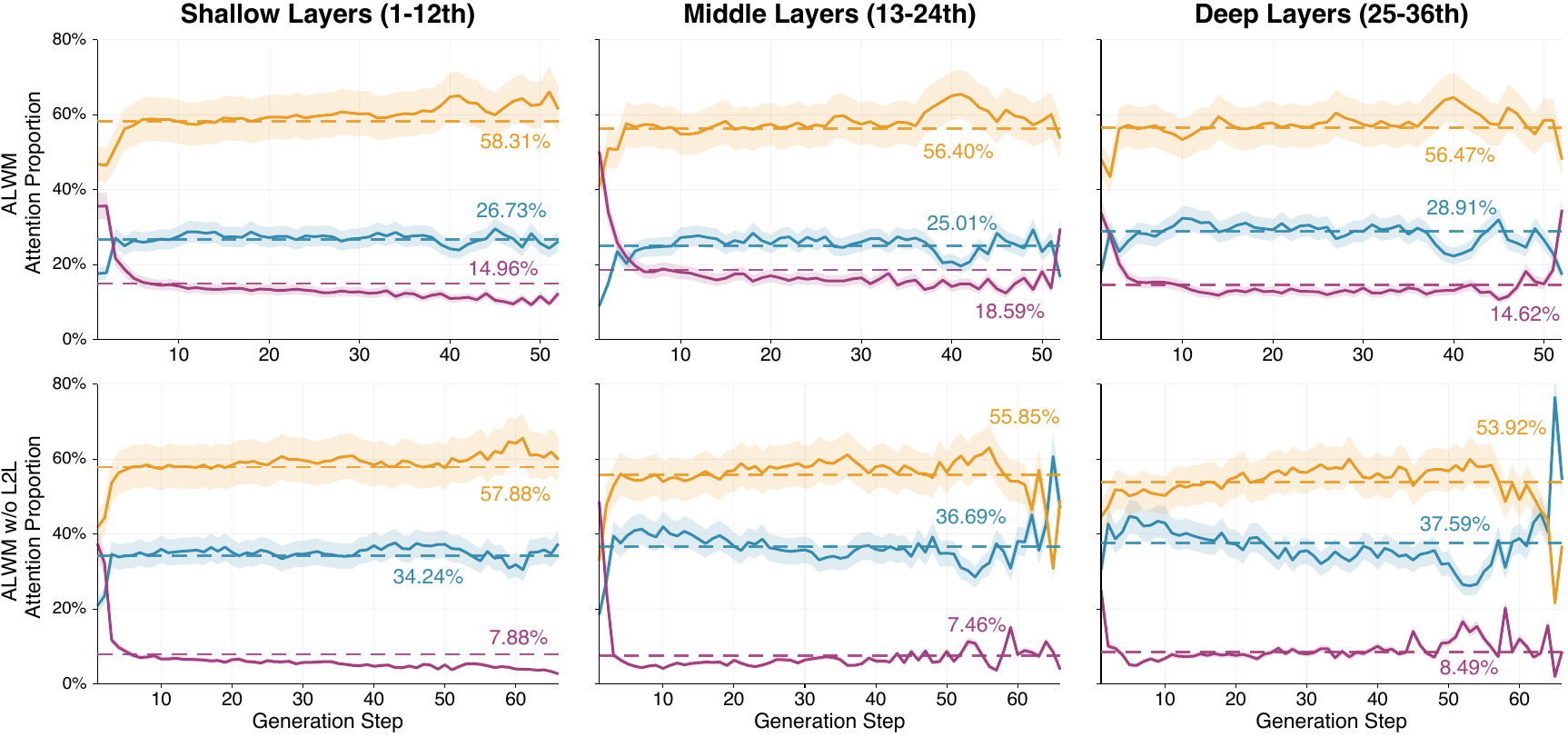}
    \caption{
    Attention visualization during prediction generation.
    The top and bottom rows compare ALWM and a variant without
    the Latent-to-Language (L2L) decoding.
    Colored curves show the relative attention allocated to
    \textcolor{attnObs}{\textbf{observation}} tokens,
    \textcolor{attnRea}{\textbf{reasoning}} tokens, and
    \textcolor{attnLat}{\textbf{latent}} states in the preceding
    reasoning sequence, normalized across these three components.
    Dashed lines indicate the corresponding averages over generation steps.
}
    \label{fig:6}
\end{figure*}

\Cref{tab:twiffbench} further examines ALWM's generalization to open-ended question answering. Moving beyond FutureBench's selection of plausible event sequences, TwiFF-Bench requires models to formulate procedural guidance and reason about camera movements such as tracking, zooming, and reframing. Anticipation thus encompasses both evolving scene content and changes in viewpoint. Alongside general-purpose MLLMs, this evaluation includes unified understanding and generation models, notably Zebra-CoT and ThinkMorph, that use generated images as intermediate reasoning states.

ALWM maintains its advantage in this setting, achieving the highest reported Answer, Reasoning, and Overall scores of 2.31, 3.26, and 2.79, respectively. Complementing the language-space comparisons on FutureBench, its performance against image-space approaches highlights the value of a compact yet semantically accessible predictive representation. These results support a central premise of ALWM: effective anticipation depends on retaining consequential visual information, without requiring the reconstruction of incidental appearance details. By combining compact representations with explicit supervision of their semantic content, ALWM offers an effective alternative to visual synthesis and extends its predictive capabilities to more varied, open-ended reasoning tasks.

\subsection{Analysis of Latent Reasoning}

\begin{table*}[t]
    \centering
    \caption{
        Latent perturbation analysis of ALWM and its L2L-excluded variant on a randomly sampled subset of FutureBench.
        $\Delta\mathrm{PPL}$ denotes the mean increase in perplexity relative to the unperturbed condition,
        evaluated on the same original output sequence for each sample.
    }
    \label{tab:latent_perturbation}
    \vskip -0.04in
    \small
    \setlength{\tabcolsep}{7pt}
    \renewcommand{\arraystretch}{1.15}

    \resizebox{\textwidth}{!}{%
    \begin{tabular}{lcccccc}
        \toprule
        \multirow{2}{*}{\textbf{Perturbation}}
        & \multicolumn{3}{c}{\textbf{ALWM}}
        & \multicolumn{3}{c}{\textbf{ALWM w/o L2L}} \\
        \cmidrule(lr){2-4}
        \cmidrule(lr){5-7}
        & 1--3 Hop (\%)
        & Interp. (\%)
        & $\Delta\mathrm{PPL}$ (\%)
        & 1--3 Hop (\%)
        & Interp. (\%)
        & $\Delta\mathrm{PPL}$ (\%) \\
        \midrule

        \rowcolor{tablegroup}
        Original latents
        & 90.74
        & 86.96
        & --
        & 87.04
        & 84.78
        & -- \\

        Zero latents
        & \accdrop{82.41}{-8.33}
        & \accdrop{76.09}{-10.87}
        & +19.73
        & \accdrop{84.26}{-2.78}
        & \accdrop{83.70}{-1.08}
        & +6.15 \\

        Scale-matched random noise
        & \accdrop{82.41}{-8.33}
        & \accdrop{77.17}{-9.79}
        & +17.68
        & \accdrop{85.19}{-1.85}
        & \accdrop{82.61}{-2.17}
        & +5.90 \\

        Cross-scene latent swaps
        & \accdrop{85.19}{-5.55}
        & \accdrop{82.61}{-4.35}
        & +6.34
        & \accdrop{86.11}{-0.93}
        & \accdrop{84.78}{-0.00}
        & +3.13 \\

        \bottomrule
    \end{tabular}%
    }
    \vskip -0.1in
\end{table*}

Beyond overall effectiveness, we further examine the contribution of latent-space modeling from three complementary perspectives: training data usage in \cref{sec:431}, the model's reliance on latent states in \cref{sec:432,sec:433}, and the semantic quality of their encoded information in \cref{sec:434,sec:435}.

\subsubsection{Ablation of Data Usage}\label{sec:431}

To distinguish the benefits of task-specific training data from those associated with latent-space modeling, we apply the Stage 3 SFT and RL procedures directly to the Qwen3-VL-Instruct baseline, without inserting latent states between the \texttt{<reasoning>} and \texttt{<prediction>} components. Stages 1 and 2 are excluded because they primarily focus on latent supervision.

\begin{table*}[t]
    \centering
    \caption{
        Semantic probing accuracy (\%) for context and future
        information under different representation settings.
        Input specifies the video segment provided to the model,
        and Target indicates the intended temporal content of
        the representation.
        Self-generated states are predicted from the observed
        context using ALWM or its w/o L2L variant.
        Gray values indicate probing results for the non-target
        temporal segment.
    }
    \label{tab:latent_semantics}
    \vskip -0.04in
    \small
    \setlength{\tabcolsep}{5pt}
    \renewcommand{\arraystretch}{1.15}

    \resizebox{0.9\textwidth}{!}{%
    \begin{tabular}{lll*{8}{c}}
        \toprule
        \multirow{2}{*}{\textbf{Input}}
        & \multirow{2}{*}{\textbf{Encoding}}
        & \multirow{2}{*}{\textbf{Target}}
        & \multicolumn{4}{c}{\textbf{Context}}
        & \multicolumn{4}{c}{\textbf{Future}} \\
        \cmidrule(lr){4-7}
        \cmidrule(lr){8-11}
        & &
        & L1 & L2 & L3 & Overall
        & L1 & L2 & L3 & Overall \\
        \midrule

        \multicolumn{3}{l}{Random}
        & \offtarget{25.00} & \offtarget{25.00} & \offtarget{25.00} & \offtarget{25.00}
        & \offtarget{25.00} & \offtarget{25.00} & \offtarget{25.00} & \offtarget{25.00} \\
        \midrule

        Context
        & Raw encoder
        & Context
        & 98.73 & 92.41 & 67.09 & 86.08
        & \offtarget{78.48}
        & \offtarget{59.49}
        & \offtarget{50.63}
        & \offtarget{62.87} \\

        Context
        & Compressor
        & Context
        & 96.20 & 73.42 & 41.77 & 70.46
        & \offtarget{82.28}
        & \offtarget{65.82}
        & \offtarget{48.10}
        & \offtarget{65.40} \\
        \midrule

        Future
        & Raw encoder
        & Future
        & \offtarget{89.87}
        & \offtarget{74.68}
        & \offtarget{37.97}
        & \offtarget{67.51}
        & 94.94 & 89.87 & 65.82 & 83.54 \\

        Future
        & Compressor
        & Future
        & \offtarget{87.34}
        & \offtarget{62.03}
        & \offtarget{37.97}
        & \offtarget{62.45}
        & 88.61 & 77.22 & 49.37 & 71.73 \\
        \midrule

        \rowcolor{tableours}
        Context
        & \textbf{Self-generated (ALWM)}
        & Future
        & \offtarget{15.19}
        & \offtarget{70.89}
        & \offtarget{48.10}
        & \offtarget{44.73}
        & 84.81 & 64.56 & 41.77 & 63.71 \\

        Context
        & Self-generated (w/o L2L)
        & Future
        & \offtarget{18.99}
        & \offtarget{30.38}
        & \offtarget{48.10}
        & \offtarget{32.49}
        & 68.35 & 37.97 & 40.51 & 48.95 \\

        \bottomrule
    \end{tabular}%
    }
    \vskip -0.1in
\end{table*}

As shown in \cref{tab:reasoning_space}, ALWM achieves the highest accuracy across all task categories, substantially outperforming the language-space SFT + RL variant by 5.77 percentage points overall, from 82.77\% to 88.54\%. These results provide direct empirical evidence for the effectiveness of ALWM's latent-space modeling. Interestingly, the overall ranking reverses under SFT alone, with the language-space variant achieving 58.62\% compared with 57.01\% for ALWM without RL. A subtask-level comparison clarifies this reversal: latent-space SFT outperforms its language-space counterpart across all three extrapolation settings, but falls behind on interpolation, scoring 55.01\% versus 61.35\%. This contrast suggests that latent-space SFT initially favors forward event progression, consistent with its context-to-future supervision. Subsequent RL extends this advantage to interpolation, broadening the applicability of the learned representations and more fully realizing their potential for temporal reasoning.

The language-space results further highlight the complementary roles of SFT and RL. Direct RL raises overall accuracy from 54.73\% to 72.25\%, yet remains 10.52 percentage points below SFT + RL. Despite their modest standalone gains, supervised demonstrations therefore appear to provide a valuable foundation for subsequent policy optimization, emphasizing the importance of the data demonstration alongside the representational space.

\subsubsection{Attention Visualization}\label{sec:432}

To examine how actively the model draws on its generated latent states for future-event prediction, we visualize attention allocation as an intuitive indicator of latent utilization. We compare ALWM with its w/o L2L (Latent-to-Language) decoding variant, a vanilla latent-reasoning baseline sharing the joint-context decoding paradigm of Future-L1~\citep{jiang2026futurel1}. This variant retains autoregressive latent generation but replaces latent alignment and independent latent-to-language decoding with end-to-end textual supervision conditioned on the original video and the mixed text--latent context. As shown in \cref{fig:6}, we track the relative attention allocated to tokens enclosed by the \texttt{<observation>} and \texttt{<reasoning>} tag pairs and to continuous latent states, shown in blue, orange, and purple, respectively. These proportions are visualized across generation steps for shallow, middle, and deep layers.

The resulting attention profiles reveal consistently stronger attention to latent states in ALWM across all three depth ranges. Its mean latent attention shares are approximately 1.90, 2.49, and 1.72 times those of the variant in the shallow, middle, and deep layers, respectively. The middle layers show the strongest increase, from 7.46\% to 18.59\%. This difference persists throughout most of prediction generation, indicating sustained attention to latent representations beyond their initial introduction. These observations support the intended role of latent-to-language supervision in promoting latent utilization and suggest that more effective use of these representations contributes to ALWM's performance advantage.

\subsubsection{Latent Perturbation Analysis}\label{sec:433}

Complementing the process-level evidence from attention, we examine the downstream consequences of disrupting latent states to assess whether predictions depend on their encoded information. During inference, we apply three perturbations: replacing generated latents with zeros, substituting scale-matched random noise, and swapping latent states between scenes. Alongside answer accuracy, we report $\Delta\mathrm{PPL}$ as the mean per-sample percentage increase in perplexity relative to the unperturbed condition, keeping each sample's original output sequence fixed across conditions.

\begin{figure*}[t]
    \centering
    \includegraphics[width=\linewidth]{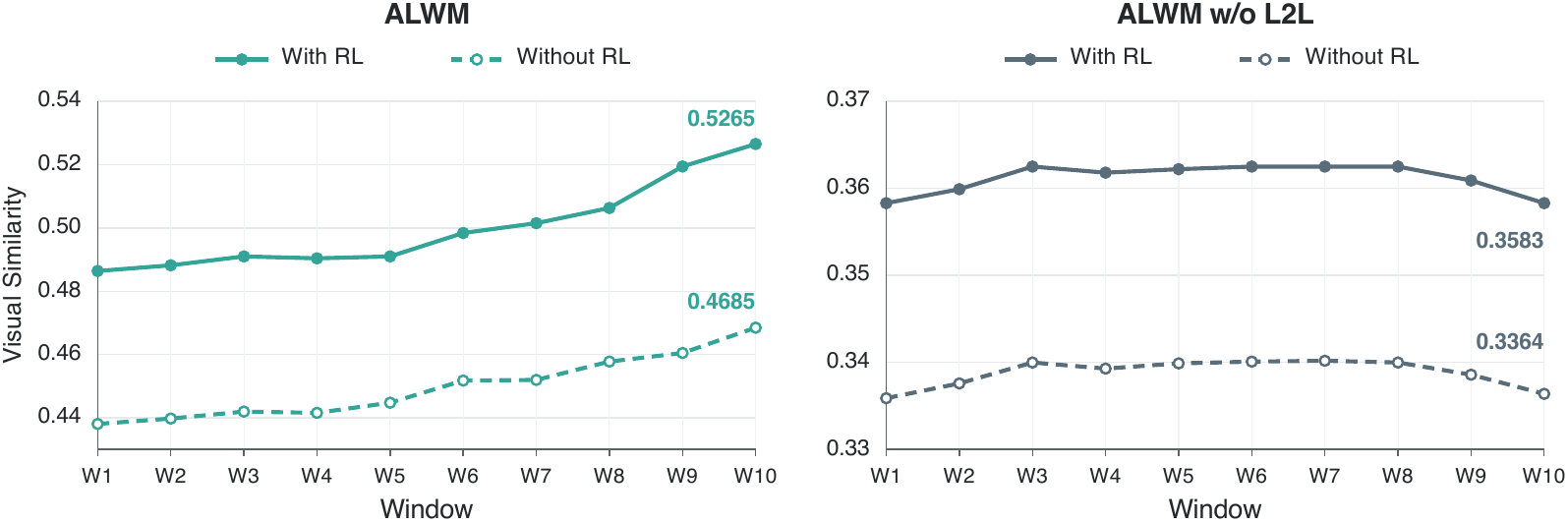}
    \caption{
    Similarity between generated latent states and the compressed latent tokens of different video windows.
    W1--W10 denote equally spaced sliding windows progressing from the observed context toward the future, with W10 corresponding to the ground-truth future segment.
    Solid and dashed lines indicate models with and without RL, respectively.
    }
    \label{fig:7}
    \vskip -0.1in
\end{figure*}

As shown in \cref{tab:latent_perturbation}, ALWM exhibits larger accuracy drops and perplexity increases than its w/o L2L variant under all three perturbations on the analyzed subset. For example, zeroing latent states reduces ALWM's interpolation accuracy by 10.87 percentage points and increases perplexity by 19.73\%, compared with 1.08 percentage points and 6.15\% for the variant. Scale-matched noise produces a similar contrast. Cross-scene swaps also impair ALWM's accuracy in both settings, despite retaining model-generated latent states, supporting its dependence on sample-specific latent content beyond the mere presence of latent positions. Together with the attention analysis, these results indicate that ALWM's stronger engagement with latent states is accompanied by greater downstream dependence on their information, consistent with latent-to-language supervision promoting their effective use in prediction.

\subsubsection{Latent Semantics Probing}\label{sec:434}

Encoding meaningful information in latent states is as important as learning to use them. We therefore examine their semantic content through three progressively finer levels of probing, denoted L1--L3. L1 assesses the overall scene, setting, and main activity, while L2 examines the participating entities, their salient attributes, and interactions. L3 further probes the temporal organization of events, including their order and associated state changes. Using 79 videos from FutureBench~\citep{wang2026nep}, we construct 474 four-option questions through video-grounded generation and fresh-context blind review with Gemini 3.1 Pro~\citep{google2026gemini31}. Each observed and future segment receives one question per level, enabling separate assessments of contextual and anticipated event semantics.

\begin{table*}[t]
    \centering
    \caption{
    Ablation of ALWM's training recipe.
    $A_0$ and $A_1$ denote the original backbone and its direct-RL
    counterpart, respectively.
    Each $B_k$--$C_k$ pair represents the same configuration before
    and after RL, with $B_0$ and $C_0$ following the standard ALWM pipeline.
    The semantic probing column reports overall semantic probing accuracy
    under the future setting used in \cref{tab:latent_semantics}.
    }
    \label{tab:training_pipeline}
    \vskip -0.04in

    \setlength{\tabcolsep}{7pt}
    \renewcommand{\arraystretch}{1.18}
    \small
    \resizebox{0.78\textwidth}{!}{%
    \begin{tabular}{@{}ccccccccc@{}}
        \toprule
        \multirow{2}{*}{\textbf{ID}}
        & \multirow{2}{*}{\textbf{Latent}}
        & \multirow{2}{*}{\textbf{S1}}
        & \multirow{2}{*}{\textbf{S2}}
        & \multicolumn{2}{c}{\textbf{S3}}
        & \multicolumn{2}{c}{\textbf{FutureBench (\%)}}
        & \multirow{2}{*}{\shortstack{\textbf{Semantic}\\
                                      \textbf{Probing (\%)}}} \\
        \cmidrule(lr){5-6}
        \cmidrule(lr){7-8}
        & & & & SFT & RL & 1--3 Hop & Interp. & \\
        \midrule

        $A_0$
        & $\times$
        & $\times$
        & $\times$
        & $\times$
        & $\times$
        & 54.85 & 54.60 & -- \\

        $A_1$
        & $\times$
        & $\times$
        & $\times$
        & $\times$
        & $\checkmark$
        & 71.25 & 73.42 & -- \\

        \midrule

        $B_0$
        & $\checkmark$
        & Standard
        & $\checkmark$
        & With replay
        & $\times$
        & 58.73 & 55.01 & 60.32 \\

        \rowcolor{tableours}
        $C_0$
        & $\checkmark$
        & Standard
        & $\checkmark$
        & With replay
        & $\checkmark$
        & \textbf{89.95}
        & \textbf{86.91}
        & \textbf{63.70} \\

        \midrule

        $B_1$
        & $\times$
        & $\times$
        & $\times$
        & Text-only
        & $\times$
        & 56.26 & 61.35 & -- \\

        $C_1$
        & $\times$
        & $\times$
        & $\times$
        & Text-only
        & $\checkmark$
        & 82.36 & 83.23 & -- \\

        \addlinespace[3pt]

        $B_2$
        & $\checkmark$
        & Full coverage
        & $\checkmark$
        & With replay
        & $\times$
        & 55.03 & 56.24 & 58.82 \\

        $C_2$
        & $\checkmark$
        & Full coverage
        & $\checkmark$
        & With replay
        & $\checkmark$
        & 88.89 & 85.69 & 61.59 \\

        \addlinespace[3pt]

        $B_3$
        & $\checkmark$
        & \multicolumn{2}{c}{Joint end-to-end}
        & With replay
        & $\times$
        & 56.44 & 56.65 & 46.04 \\

        $C_3$
        & $\checkmark$
        & \multicolumn{2}{c}{Joint end-to-end}
        & With replay
        & $\checkmark$
        & 87.13 & 85.28 & 48.95 \\

        \addlinespace[3pt]

        $B_4$
        & $\checkmark$
        & Standard
        & $\checkmark$
        & No replay
        & $\times$
        & 61.02 & 60.74 & 56.44 \\

        $C_4$
        & $\checkmark$
        & Standard
        & $\checkmark$
        & No replay
        & $\checkmark$
        & 85.71 & 85.48 & 57.60 \\

        \bottomrule
    \end{tabular}%
    }
    \vskip -0.1in
\end{table*}

\Cref{tab:latent_semantics} first reveals a clear compression trade-off. For context representations, compression reduces L1 accuracy by only 2.53 percentage points, compared with 18.99 and 25.32 points at L2 and L3, respectively. A similar pattern appears for future-video representations, suggesting that compression largely preserves global semantics while reducing the accessibility of finer entity and temporal details. Interestingly, compressed context achieves slightly higher overall future-probing accuracy than raw context, at 65.40\% versus 62.87\%. This suggests that a compact representation can retain useful predictive cues despite losing some fine-grained information.

Without access to future video, ALWM's generated latents achieve 63.70\% overall accuracy on future probes, well above the 25\% chance level and substantially exceeding the variant's 48.95\%. The advantage is concentrated at L1 and L2, indicating stronger accessibility of future scene and entity semantics. Together, these results support the effectiveness of our training framework in learning semantically informative latent representations for modeling future events.

\subsubsection{Visual Similarity Analysis}\label{sec:435}

Beyond semantic probing, similarity to video features offers a complementary way to examine which temporal segments are reflected in generated latent states. We therefore compare these states with compressed tokens extracted from ten equally spaced sliding windows (W1--W10), progressing from the observed context to the ground-truth future segment at W10. This comparison includes ALWM and its w/o L2L variant, both before and after RL.

\begin{table*}[t]
    \centering
    \caption{
        Ablation of compressor architecture and training data.
        Held-out caption perplexity is evaluated separately on
        V1-33K and $\mathcal{D}_1$, while FutureBench reports the
        overall accuracy of the resulting ALWM model.
    }
    \label{tab:compressor_ablation}
    \vskip -0.04in
    \setlength{\tabcolsep}{6pt}
    \renewcommand{\arraystretch}{1.15}
    \resizebox{0.78\textwidth}{!}{%
    \begin{tabular}{lcccc}
        \toprule
        \multirow{2}{*}{\textbf{Architecture}}
        & \multirow{2}{*}{\textbf{Training Data}}
        & \multicolumn{2}{c}{\textbf{Held-out PPL} }
        & \multirow{2}{*}{{\shortstack{\textbf{FutureBench}\\
                                      (\%)}}} \\
        \cmidrule(lr){3-4}
        & & V1-33K & $\mathcal{D}_1$ & \\
        \midrule

        Temporal Pooling + MLP
        & V1-33K
        & 8.25
        & 17.18
        & 84.28\\

        Temporal Pooling + MLP
        & $\mathcal{D}_1$
        & 13.04
        & 7.35
        & 86.17\\

        \midrule
        Perceiver-Style~\citep{jaegle2021perceiver}
        & V1-33K
        & 7.70
        & 15.31
        & 85.89\\

        Perceiver-Style~\citep{jaegle2021perceiver}
        & $\mathcal{D}_1$
        & 11.90
        & 5.82
        & 87.50\\

        \midrule
        TokenLearner-style~\citep{ryoo2021tokenlearner}
        & V1-33K
        & 6.83
        & 13.56
        & 86.74\\

        \rowcolor[RGB]{225,225,255}
        TokenLearner-style~\citep{ryoo2021tokenlearner}
        & $\mathcal{D}_1$
        & 10.60
        & 5.43
        & 88.54 \\

        \bottomrule
    \end{tabular}%
    }
    \vskip -0.1in
\end{table*}

As shown in \cref{fig:7}, ALWM exhibits a clear upward similarity trend as the windows approach the actual future. This pattern appears both before and after RL, with the final model increasing from 0.4864 at W1 to 0.5265 at W10. In contrast, the variant remains nearly constant across windows in both training conditions. This distinction suggests that ALWM's generated states capture visual information more specifically associated with future events.

RL further strengthens this predictive alignment, raising ALWM's similarity at W10 from 0.4685 to 0.5265 and widening the gap between the context and future windows. Notably, this improvement emerges even though continuous latent positions are excluded from the RL loss. Optimization at textual positions thus improves the alignment of the underlying latent representations, providing complementary evidence that the model's textual predictions depend meaningfully on their encoded information.

Taken together, these analyses demonstrate that ALWM realizes its goal of building meaningful internal representations in latent space, both encoding predictive information and effectively using it for downstream reasoning.

\subsection{Analysis of General Performance}

To complement the preceding analyses, we examine the training pipeline and key design choices through targeted ablations. We then investigate errors quantitatively and qualitatively, followed by representative case studies that illustrate ALWM's strengths and limitations.

\subsubsection{Training Pipeline Analysis}

\begin{figure*}[t]
    \centering
    \includegraphics[width=0.84\linewidth]{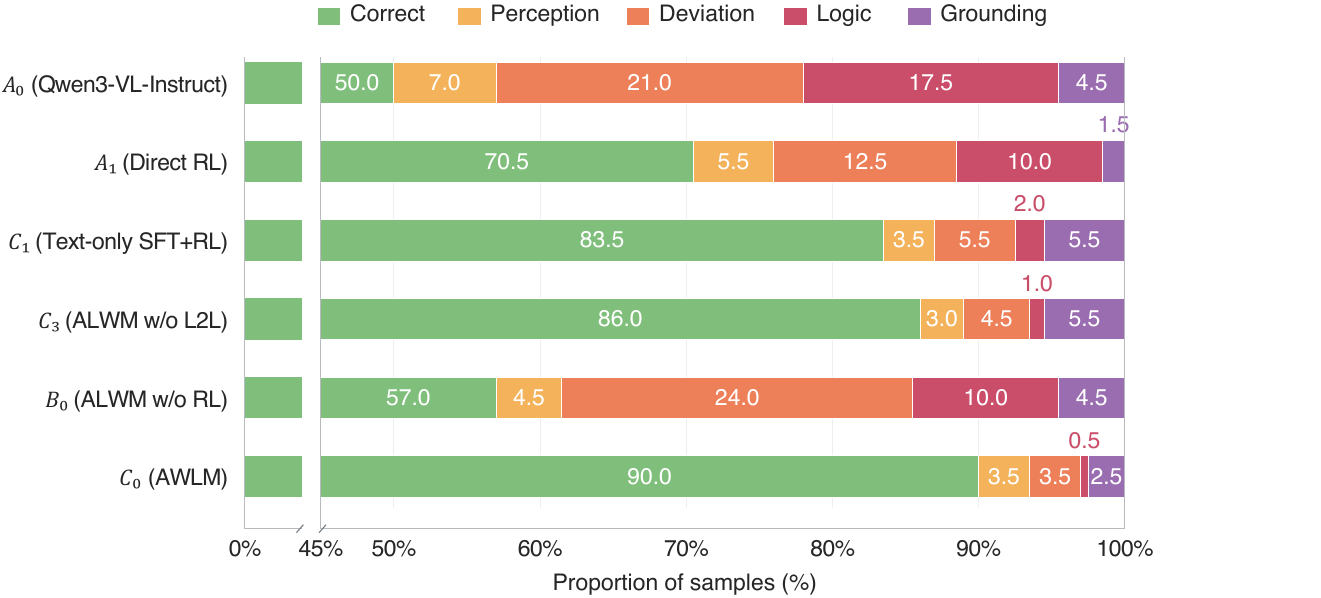}
    \caption{
    Error analysis of model variants on a 200-sample subset of FutureBench. Each bar shows the proportion of correct predictions and the four error categories. The x-axis is truncated at 45\% to highlight the error regions.
    }
    \label{fig:8}
    \vskip -0.1in
\end{figure*}

We begin by examining how the training schedule shapes both downstream prediction and the semantic quality of latent representations. \Cref{tab:training_pipeline} compares paths from the original backbone through SFT and subsequent RL. Consistent with the preceding analyses, RL substantially improves every SFT configuration, with the standard ALWM pipeline achieving the strongest final results across all three metrics. However, higher downstream accuracy immediately after SFT does not necessarily coincide with richer latent semantics or better performance after RL, highlighting the importance of evaluating the complete training trajectory. Having examined the text-only and joint end-to-end variants above, we now focus on S1 data coverage and S2 replay during S3 SFT.

\begin{figure*}[!t]
    \centering
    \includegraphics[width=0.96\linewidth]{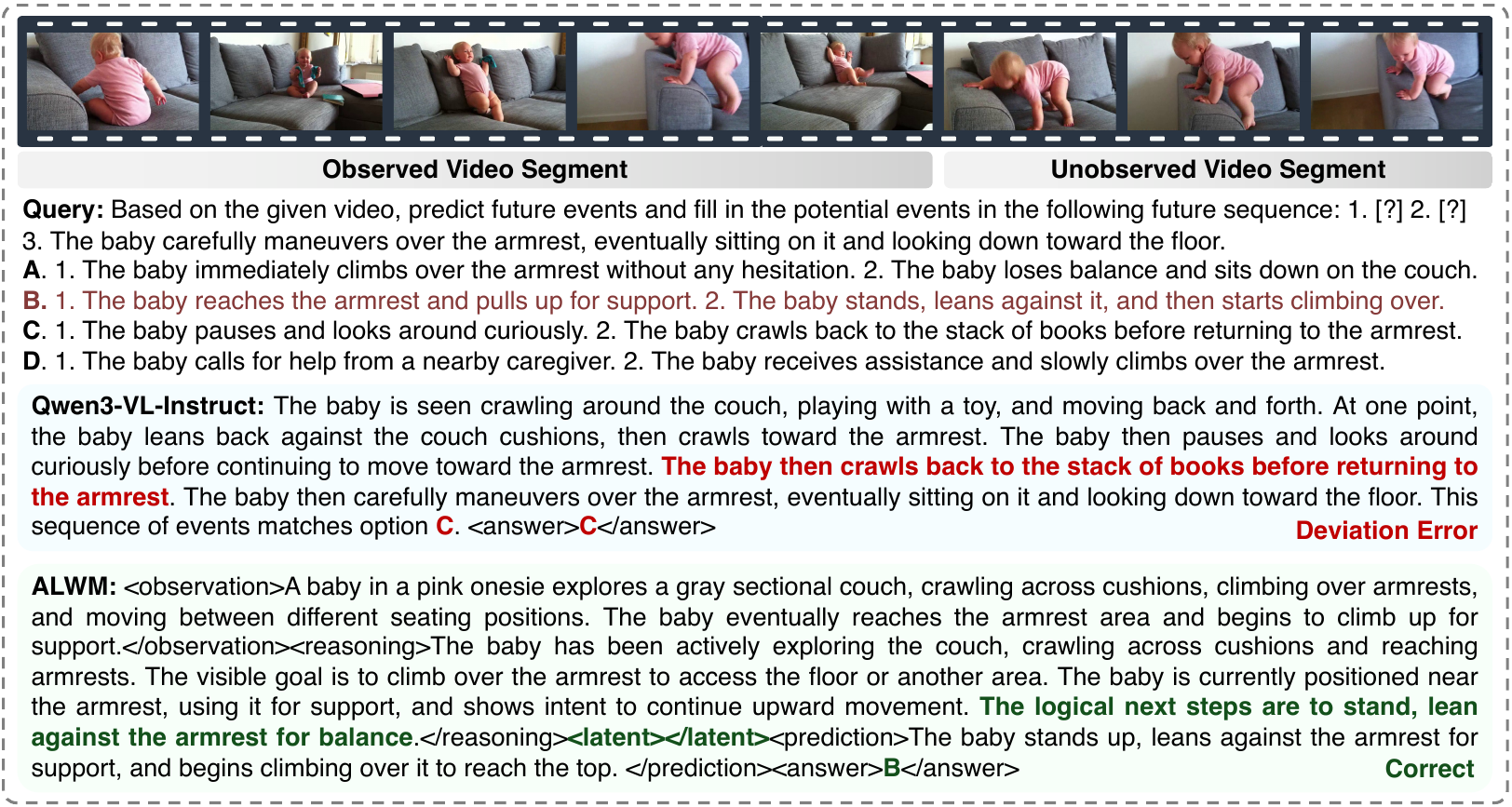}
    \vskip -0.04in
    \caption{
    Qualitative comparison of ALWM and Qwen3-VL-Instruct on a FutureBench example. The query requires anticipating the baby's action sequence leading to climbing the armrest, with ALWM answering correctly while Qwen3-VL-Instruct mistakenly predicts a return to the books.
    }
    \label{fig:9}
    \vskip -0.1in
\end{figure*}

\textbf{Full S1 coverage ($B_2 \rightarrow C_2$ vs.\ $B_0 \rightarrow C_0$).}
The full-coverage variant extends S1 to a complete pass over its training set, allocating more updates to initial latent alignment. Despite this larger budget, $B_2, C_2$ offer no corresponding improvement over $B_0, C_0$ in both FutureBench settings, with semantic probing accuracy also decreasing from 63.70\% to 61.59\%. We hypothesize that compressed visual targets may not fully coincide with the representations best suited to anticipatory reasoning. The RL-induced changes in latent similarity shown in \cref{fig:7} provide complementary evidence that task-oriented optimization continues to shape these representations beyond initialization. Prolonged alignment may therefore constrain latent learning too closely to the compressed targets, limiting the model's flexibility to explore more task-adapted predictive representations.

\textbf{Removing replay ($B_4 \rightarrow C_4$ vs.\ $B_0 \rightarrow C_0$).}
A different trade-off emerges when S2 replay is removed and its updates are reassigned to the main SFT task. This increases downstream accuracy at $B_4$, but reduces semantic probing accuracy from 60.32\% to 56.44\%, suggesting that stronger immediate task adaptation can accompany weaker latent semantics. Moreover, this task advantage does not persist after RL: $C_4$ trails $C_0$ by 4.24 and 1.43 percentage points on extrapolation and interpolation, respectively, while retaining a lower probing score. This pattern supports replay as a means of balancing downstream adaptation with the preservation of meaningful latent representations.

\subsubsection{Compressor Selection}

As the compressor forms the foundation for subsequent latent learning, we investigate how its architecture and training data affect reconstruction quality and downstream performance. Specifically, we compare three architectures trained on either the original V1-33K annotations or our curated $\mathcal{D}_1$. Caption perplexity is measured on two held-out sets of 500 segments each, drawn from the original and reannotated data, respectively, while the resulting ALWM model's FutureBench accuracy indicates how effectively these representations support anticipatory reasoning.

\begin{figure*}[!t]
    \centering
    \includegraphics[width=0.96\linewidth]{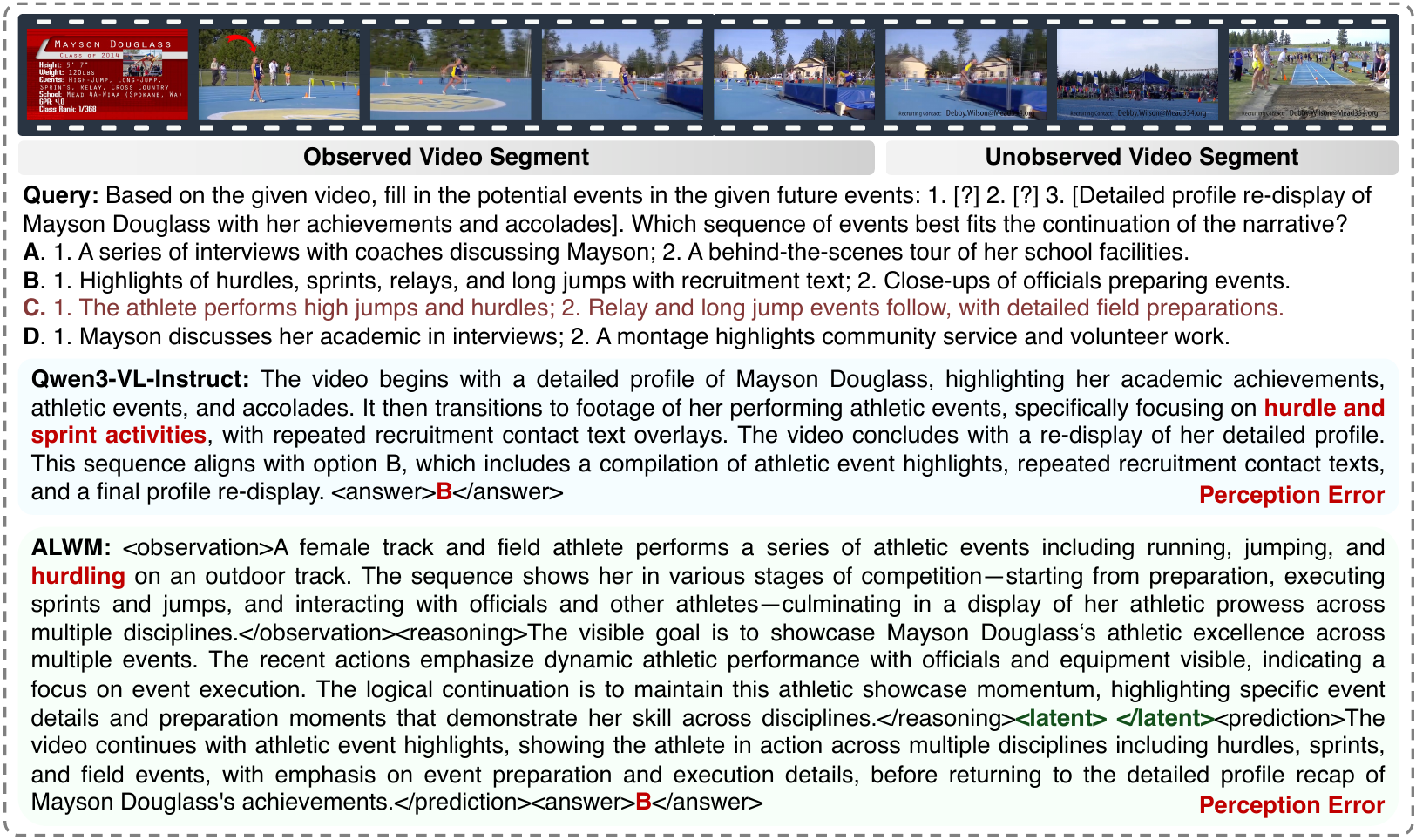}
    \vskip -0.04in
    \caption{
    Qualitative comparison of ALWM and Qwen3-VL-Instruct on another FutureBench example. The query requires fine-grained recognition and anticipation of athletic events, with both models answering incorrectly after overlooking distinctive high-jump cues despite capturing the overall sporting narrative.
    }
    \label{fig:10}
    \vskip -0.1in
\end{figure*}

The results in \cref{tab:compressor_ablation} first highlight the distinction between fitting an annotation distribution and learning useful predictive representations. Each architecture achieves lower perplexity on a given held-out set when trained on the corresponding annotation source. Yet the two sources yield different downstream benefits: training on $\mathcal{D}_1$ consistently improves FutureBench accuracy by 1.61--1.89 percentage points, even as perplexity on the original V1-33K annotations increases. Thus, stronger reconstruction of the original captions does not necessarily provide better supervision for anticipation. Instead, the consistent downstream gains suggest that our reannotated segment-caption pairs convey more informative, task-relevant content.

Within each training source, the architectural comparison further favors TokenLearner-style compression, which achieves the lowest perplexity on both held-out sets and the highest FutureBench accuracy. Its combination with $\mathcal{D}_1$ reaches a caption perplexity of 5.43 on the reannotated held-out set and downstream accuracy of 88.54\%, exceeding the Perceiver-style and temporal-pooling alternatives by 1.04 and 2.37 percentage points, respectively. This advantage supports content-adaptive token aggregation as an effective way to preserve predictive information, without requiring the more elaborate attention-based design of the Perceiver-style alternative. Together, these findings motivate our selection of TokenLearner-style compression paired with curated caption supervision.

\subsubsection{Error Analysis}

Beyond aggregate performance, we examine errors in the generated textual responses to identify which aspects of reasoning benefit from latent modeling. Specifically, we compare six model variants on a 200-sample subset of FutureBench. Inspired by prior error analyses~\citep{chan2026benchmarking,wu2026mvei}, we organize the observed failures into four categories. \textit{Perception Error} captures incorrect interpretations of visual evidence, while \textit{Logic Error} concerns inconsistencies or contradictions within the reasoning itself. \textit{Deviation Error} describes a mistaken intermediate inference that steers subsequent reasoning toward an incorrect outcome. Finally, \textit{Grounding Error} arises when the final answer is not adequately supported by the preceding reasoning.

As shown in \cref{fig:8}, ALWM achieves the highest proportion of correct predictions at 90.0\%, exceeding the 83.5\% of text-only SFT+RL. The error breakdown locates this advantage primarily in the reasoning process: while perception errors remain unchanged at 3.5\%, deviation, logic, and grounding errors decrease from 5.5\%, 2.0\%, and 5.5\% to 3.5\%, 0.5\%, and 2.5\%, respectively. These reductions suggest that latent modeling helps maintain coherent intermediate inferences and align final answers with the preceding analysis. The comparison with the w/o L2L variant reinforces the latter benefit, as grounding errors show the largest reduction, supporting the role of latent-to-language supervision in connecting predictive representations with textual conclusions.

RL further strengthens this connection by improving the reliability of the reasoning trajectory. Without RL, ALWM still exhibits a deviation error rate of 24.0\%, which falls to 3.5\% after task-oriented optimization. This contrast suggests that learning predictive representations and translating them into reliable reasoning are complementary requirements. The final model benefits from both, reducing the tendency to follow mistaken intermediate conclusions while producing answers more consistent with its analysis.

\subsubsection{Case Analysis}
To complement the quantitative error analysis, we compare the textual reasoning and final answers of ALWM and its Qwen3-VL-Instruct baseline on two representative FutureBench examples. In \cref{fig:9}, the baseline incorrectly carries the baby's earlier interaction with the books into the predicted sequence, losing focus on the progression toward climbing the armrest. ALWM instead recognizes the armrest's supporting role and connects standing, leaning, and climbing into a coherent sequence that leads to the specified final state. Its correct prediction reflects a more focused use of relevant visual cues and temporal constraints, consistent with the reduction in deviation errors reported above.

In \cref{fig:10}, both models make a more subtle error. ALWM captures the overall progression from athletic demonstrations to a profile recap, but overlooks distinctive high-jump cues and selects an option emphasizing hurdles and sprints. The semantic overlap between the competing options complicates this fine-grained distinction, despite the model's broadly plausible interpretation of the sporting narrative. This failure highlights a remaining limitation: coherent reasoning still depends on accurate visual recognition. With the vision encoder frozen during training, perceptual weaknesses inherited from pretraining may continue to constrain ALWM's predictions, particularly for events distinguished by subtle visual details.

\section{Conclusion}\label{sec:5}

Collectively, this paper investigates latent-space modeling of internal world representations for anticipation in VEP. To this end, we develop a three-stage training framework: future latent alignment initializes predictive representations through supervision from compressed future-video tokens, latent-to-language decoding encourages informative and usable latent states by reconstructing future-event descriptions from them alone, and end-to-end SFT and RL jointly optimize latent prediction and textual reasoning for downstream tasks. Together, these stages yield ALWM. Extensive experiments demonstrate substantial improvements in both the semantic information encoded in latent states and their effective utilization, translating into superior performance on training-aligned extrapolation and generalization to interpolation and open-ended question answering. These findings establish accessible latent world modeling as a promising direction for further exploration.

\section*{AI Use Statement}
We used multimodal language models to generate and review annotations, and a language model to assess reasoning during reinforcement learning and evaluation. We also used AI tools to assist with drafting, language editing, and \LaTeX{} formatting.

\section*{Impact Statement}
Video event prediction could help assistive systems anticipate the next step in an activity. A plausible continuation of a video, however, is not evidence of a person's intentions or future actions. Applications involving people should protect the privacy of those recorded, communicate uncertainty, and avoid using predictions alone to make consequential decisions about individuals.

\bibliography{main}

\begin{thebibliography}{67}
\providecommand{\natexlab}[1]{#1}
\providecommand{\url}[1]{\texttt{#1}}
\expandafter\ifx\csname urlstyle\endcsname\relax
  \providecommand{\doi}[1]{doi: #1}\else
  \providecommand{\doi}{doi: \begingroup \urlstyle{rm}\Url}\fi

\bibitem[{Anthropic}(2026)]{anthropic2026sonnet5}
{Anthropic}.
\newblock {Claude Sonnet 5} system card.
\newblock Technical report, Anthropic, 2026.
\newblock URL \url{https://www.anthropic.com/claude-sonnet-5-system-card}.

\bibitem[Assran et~al.(2025)Assran, Bardes, Fan, Garrido, et~al.]{assran2025vjepa2}
Assran, M., Bardes, A., Fan, D., Garrido, Q., et~al.
\newblock {V-JEPA 2}: Self-supervised video models enable understanding, prediction and planning.
\newblock arXiv preprint arXiv:2506.09985, 2025.

\bibitem[Bai et~al.(2025{\natexlab{a}})Bai, Cai, Chen, Chen, et~al.]{bai2025qwen3vl}
Bai, S., Cai, Y., Chen, R., Chen, K., et~al.
\newblock {Qwen3-VL} technical report.
\newblock arXiv preprint arXiv:2511.21631, 2025{\natexlab{a}}.

\bibitem[Bai et~al.(2025{\natexlab{b}})Bai, Chen, Liu, Wang, et~al.]{bai2025qwen25vl}
Bai, S., Chen, K., Liu, X., Wang, J., et~al.
\newblock {Qwen2.5-VL} technical report.
\newblock arXiv preprint arXiv:2502.13923, 2025{\natexlab{b}}.

\bibitem[Baldassano et~al.(2017)Baldassano, Chen, Zadbood, Pillow, Hasson, and Norman]{baldassano2017discovering}
Baldassano, C., Chen, J., Zadbood, A., Pillow, J.~W., Hasson, U., and Norman, K.~A.
\newblock Discovering event structure in continuous narrative perception and memory.
\newblock \emph{Neuron}, 95\penalty0 (3):\penalty0 709--721.e5, 2017.
\newblock \doi{10.1016/j.neuron.2017.06.041}.

\bibitem[Bardes et~al.(2024)Bardes, Garrido, Ponce, Chen, Rabbat, LeCun, Assran, and Ballas]{bardes2024vjepa}
Bardes, A., Garrido, Q., Ponce, J., Chen, X., Rabbat, M., LeCun, Y., Assran, M., and Ballas, N.
\newblock Revisiting feature prediction for learning visual representations from video.
\newblock \emph{Transactions on Machine Learning Research}, 2024.

\bibitem[Chan et~al.(2026)Chan, Zhu, Jiang, Ji, Dai, Xue, Han, and Guo]{chan2026benchmarking}
Chan, C.-M., Zhu, H., Jiang, C., Ji, J., Dai, J., Xue, W., Han, S., and Guo, Y.
\newblock Benchmarking fine-grained error detection in multimodal reasoning.
\newblock In \emph{Proceedings of the 64th Annual Meeting of the Association for Computational Linguistics (Volume 1: Long Papers)}, pp.\  44672--44702. Association for Computational Linguistics, 2026.
\newblock \doi{10.18653/v1/2026.acl-long.2068}.

\bibitem[Chen et~al.(2024)Chen, Siarohin, Menapace, Deyneka, Chao, Jeon, Fang, Lee, Ren, Yang, and Tulyakov]{chen2024panda70m}
Chen, T.-S., Siarohin, A., Menapace, W., Deyneka, E., Chao, H.-w., Jeon, B.~E., Fang, Y., Lee, H.-Y., Ren, J., Yang, M.-H., and Tulyakov, S.
\newblock {Panda-70M}: Captioning {70M} videos with multiple cross-modality teachers.
\newblock In \emph{Proceedings of the IEEE/CVF Conference on Computer Vision and Pattern Recognition}, pp.\  13320--13331, 2024.
\newblock \doi{10.1109/cvpr52733.2024.01265}.

\bibitem[Chen et~al.(2025)Chen, Wu, Liu, Pan, Liu, Xie, Yu, and Ruan]{chen2025januspro}
Chen, X., Wu, Z., Liu, X., Pan, Z., Liu, W., Xie, Z., Yu, X., and Ruan, C.
\newblock {Janus-Pro}: Unified multimodal understanding and generation with data and model scaling.
\newblock arXiv preprint arXiv:2501.17811, 2025.

\bibitem[{DeepSeek-AI} et~al.(2026){DeepSeek-AI}, Xu, Lin, Xue, et~al.]{deepseek2026v4}
{DeepSeek-AI}, Xu, A., Lin, B., Xue, B., et~al.
\newblock {DeepSeek-V4}: Towards highly efficient million-token context intelligence.
\newblock arXiv preprint arXiv:2606.19348, 2026.

\bibitem[Deng et~al.(2025)Deng, Zhu, Li, Gou, Li, Wang, Zhong, Yu, Nie, Song, Shi, and Fan]{deng2025bagel}
Deng, C., Zhu, D., Li, K., Gou, C., Li, F., Wang, Z., Zhong, S., Yu, W., Nie, X., Song, Z., Shi, G., and Fan, H.
\newblock Emerging properties in unified multimodal pretraining.
\newblock arXiv preprint arXiv:2505.14683, 2025.

\bibitem[Dong et~al.(2026)Dong, Wang, Liu, Li, Hou, and Wei]{dong2026ilvr}
Dong, S., Wang, S., Liu, X., Li, C., Hou, H., and Wei, Z.
\newblock Interleaved latent visual reasoning with selective perceptual modeling.
\newblock In \emph{Proceedings of the 64th Annual Meeting of the Association for Computational Linguistics (Volume 1: Long Papers)}, pp.\  29316--29335. Association for Computational Linguistics, 2026.
\newblock \doi{10.18653/v1/2026.acl-long.1351}.

\bibitem[Dosovitskiy et~al.(2021)Dosovitskiy, Beyer, Kolesnikov, Weissenborn, Zhai, Unterthiner, Dehghani, Minderer, Heigold, Gelly, Uszkoreit, and Houlsby]{dosovitskiy2021image}
Dosovitskiy, A., Beyer, L., Kolesnikov, A., Weissenborn, D., Zhai, X., Unterthiner, T., Dehghani, M., Minderer, M., Heigold, G., Gelly, S., Uszkoreit, J., and Houlsby, N.
\newblock An image is worth 16x16 words: Transformers for image recognition at scale.
\newblock In \emph{International Conference on Learning Representations}, 2021.

\bibitem[Feng et~al.(2025)Feng, Gong, Li, Guo, Wang, Peng, Wu, Zhang, Wang, and Yue]{feng2025videor1}
Feng, K., Gong, K., Li, B., Guo, Z., Wang, Y., Peng, T., Wu, J., Zhang, X., Wang, B., and Yue, X.
\newblock {Video-R1}: Reinforcing video reasoning in {MLLMs}.
\newblock In \emph{Advances in Neural Information Processing Systems}, volume~38, pp.\  99114--99137. Curran Associates, Inc., 2025.
\newblock \doi{10.52202/085713-3310}.

\bibitem[{GLM-V Team} et~al.(2025){GLM-V Team}, Hong, Yu, Gu, et~al.]{team2025glm4v}
{GLM-V Team}, Hong, W., Yu, W., Gu, X., et~al.
\newblock {GLM-4.5V} and {GLM-4.1V-Thinking}: Towards versatile multimodal reasoning with scalable reinforcement learning.
\newblock arXiv preprint arXiv:2507.01006, 2025.

\bibitem[{Google DeepMind}(2026)]{google2026gemini31}
{Google DeepMind}.
\newblock {Gemini 3.1 Pro} model card.
\newblock Technical report, Google DeepMind, 2026.
\newblock URL \url{https://deepmind.google/models/model-cards/gemini-3-1-pro}.

\bibitem[Goyal et~al.(2024)Goyal, Ji, Rawat, Menon, Kumar, and Nagarajan]{goyal2024pause}
Goyal, S., Ji, Z., Rawat, A.~S., Menon, A.~K., Kumar, S., and Nagarajan, V.
\newblock Think before you speak: Training language models with pause tokens.
\newblock In \emph{International Conference on Learning Representations}, volume 2024, pp.\  27896--27923, 2024.

\bibitem[Gu et~al.(2026)Gu, Hao, Wang, Li, Shieh, Choi, Krishna, and Cheng]{gu2026thinkmorph}
Gu, J., Hao, Y., Wang, H., Li, L., Shieh, M.~Q., Choi, Y., Krishna, R., and Cheng, Y.
\newblock {ThinkMorph}: Emergent properties in multimodal interleaved chain-of-thought reasoning.
\newblock In \emph{International Conference on Learning Representations}, volume 2026, pp.\  141405--141447, 2026.

\bibitem[Guo et~al.(2026)Guo, Chen, Wang, Li, Zhao, Liu, Dong, Zhai, and Zhou]{guo2026beyond}
Guo, J., Chen, Y., Wang, X., Li, S., Zhao, X., Liu, H., Dong, S., Zhai, F., and Zhou, Y.
\newblock Beyond visual memory: Mechanistic diagnostics of latent visual reasoning.
\newblock arXiv preprint arXiv:2606.01287, 2026.

\bibitem[Hafner et~al.(2019)Hafner, Lillicrap, Fischer, Villegas, Ha, Lee, and Davidson]{hafner2019planet}
Hafner, D., Lillicrap, T., Fischer, I., Villegas, R., Ha, D., Lee, H., and Davidson, J.
\newblock Learning latent dynamics for planning from pixels.
\newblock In \emph{Proceedings of the 36th International Conference on Machine Learning}, volume~97 of \emph{Proceedings of Machine Learning Research}, pp.\  2555--2565. PMLR, 2019.

\bibitem[Hafner et~al.(2025)Hafner, Pasukonis, Ba, and Lillicrap]{hafner2025dreamerv3}
Hafner, D., Pasukonis, J., Ba, J., and Lillicrap, T.
\newblock Mastering diverse control tasks through world models.
\newblock \emph{Nature}, 640\penalty0 (8059):\penalty0 647--653, 2025.
\newblock \doi{10.1038/s41586-025-08744-2}.

\bibitem[Hao et~al.(2025)Hao, Sukhbaatar, Su, Li, Hu, Weston, and Tian]{hao2025coconut}
Hao, S., Sukhbaatar, S., Su, D., Li, X., Hu, Z., Weston, J., and Tian, Y.
\newblock Training large language models to reason in a continuous latent space.
\newblock In \emph{Conference on Language Modeling}, 2025.

\bibitem[Ho et~al.(2020)Ho, Jain, and Abbeel]{ho2020denoising}
Ho, J., Jain, A., and Abbeel, P.
\newblock Denoising diffusion probabilistic models.
\newblock In \emph{Advances in Neural Information Processing Systems}, volume~33, pp.\  6840--6851. Curran Associates, Inc., 2020.

\bibitem[Jaegle et~al.(2021)Jaegle, Gimeno, Brock, Vinyals, Zisserman, and Carreira]{jaegle2021perceiver}
Jaegle, A., Gimeno, F., Brock, A., Vinyals, O., Zisserman, A., and Carreira, J.
\newblock {Perceiver}: General perception with iterative attention.
\newblock In \emph{Proceedings of the 38th International Conference on Machine Learning}, volume 139 of \emph{Proceedings of Machine Learning Research}, pp.\  4651--4664. PMLR, 2021.

\bibitem[Jiang et~al.(2026)Jiang, Wu, Xia, Li, Yan, Yang, Qiao, and Wang]{jiang2026futurel1}
Jiang, T., Wu, L., Xia, S., Li, S., Yan, Z., Yang, H., Qiao, Y., and Wang, Y.
\newblock Imagine before you predict: Interleaved latent visual reasoning for video event prediction.
\newblock In \emph{Proceedings of the 2026 Conference on Empirical Methods in Natural Language Processing}, pp.\  52600--52621. Association for Computational Linguistics, 2026.

\bibitem[Jiang et~al.(2024)Jiang, Dong, Wang, Fang, Shang, Li, Jin, and Jiao]{jiang2024selfplanning}
Jiang, X., Dong, Y., Wang, L., Fang, Z., Shang, Q., Li, G., Jin, Z., and Jiao, W.
\newblock Self-planning code generation with large language models.
\newblock \emph{ACM Transactions on Software Engineering and Methodology}, 33\penalty0 (7):\penalty0 1--30, 2024.
\newblock \doi{10.1145/3672456}.

\bibitem[{Kimi Team} et~al.(2026){Kimi Team}, Bai, Bai, Bao, et~al.]{kimi2026k25}
{Kimi Team}, Bai, T., Bai, Y., Bao, Y., et~al.
\newblock {Kimi K2.5}: Visual agentic intelligence.
\newblock arXiv preprint arXiv:2602.02276, 2026.

\bibitem[Koppula \& Saxena(2016)Koppula and Saxena]{koppula2016anticipating}
Koppula, H.~S. and Saxena, A.
\newblock Anticipating human activities using object affordances for reactive robotic response.
\newblock \emph{IEEE Transactions on Pattern Analysis and Machine Intelligence}, 38\penalty0 (1):\penalty0 14--29, 2016.
\newblock \doi{10.1109/tpami.2015.2430335}.

\bibitem[Lei et~al.(2020)Lei, Yu, Berg, and Bansal]{lei2020vlep}
Lei, J., Yu, L., Berg, T., and Bansal, M.
\newblock What is more likely to happen next? video-and-language future event prediction.
\newblock In \emph{Proceedings of the 2020 Conference on Empirical Methods in Natural Language Processing}, pp.\  8769--8784. Association for Computational Linguistics, 2020.
\newblock \doi{10.18653/v1/2020.emnlp-main.706}.

\bibitem[Lewkowycz et~al.(2022)Lewkowycz, Andreassen, Dohan, Dyer, Michalewski, Ramasesh, Slone, Anil, Schlag, Gutman-Solo, Wu, Neyshabur, Gur-Ari, and Misra]{lewkowycz2022solving}
Lewkowycz, A., Andreassen, A., Dohan, D., Dyer, E., Michalewski, H., Ramasesh, V., Slone, A., Anil, C., Schlag, I., Gutman-Solo, T., Wu, Y., Neyshabur, B., Gur-Ari, G., and Misra, V.
\newblock Solving quantitative reasoning problems with language models.
\newblock In \emph{Advances in Neural Information Processing Systems}, volume~35, pp.\  3843--3857. Curran Associates, Inc., 2022.
\newblock \doi{10.52202/068431-0278}.

\bibitem[Li et~al.(2026{\natexlab{a}})Li, Wang, Fu, Yue, Cai, Zhu, Liu, Guo, Neiswanger, Huang, Goldstein, and Goldblum]{li2026zebracot}
Li, A., Wang, C.~L., Fu, D., Yue, K., Cai, Z., Zhu, W., Liu, O., Guo, P., Neiswanger, W., Huang, F., Goldstein, T., and Goldblum, M.
\newblock {Zebra-CoT}: A dataset for interleaved vision-language reasoning.
\newblock In \emph{International Conference on Learning Representations}, volume 2026, pp.\  59021--59061, 2026{\natexlab{a}}.

\bibitem[Li et~al.(2026{\natexlab{b}})Li, Sun, Liu, Wang, Wu, Yu, Barsoum, Chen, and Liu]{li2026lvr}
Li, B., Sun, X., Liu, J., Wang, Z., Wu, J., Yu, X., Barsoum, E., Chen, M., and Liu, Z.
\newblock Latent visual reasoning.
\newblock In \emph{International Conference on Learning Representations}, volume 2026, pp.\  148076--148090, 2026{\natexlab{b}}.

\bibitem[Li et~al.(2025)Li, Liu, Li, Zhang, et~al.]{li2025perception}
Li, Y., Liu, Z., Li, Z., Zhang, X., et~al.
\newblock Perception, reason, think, and plan: A survey on large multimodal reasoning models.
\newblock arXiv preprint arXiv:2505.04921, 2025.

\bibitem[Liu et~al.(2026{\natexlab{a}})Liu, Wang, Han, Wang, Liang, and Kuang]{liu2026twiff}
Liu, J., Wang, Z., Han, Z., Wang, N., Liang, G., and Kuang, K.
\newblock {TwiFF} ({Think With Future Frames}): A large-scale dataset for dynamic visual reasoning.
\newblock arXiv preprint arXiv:2602.10675, 2026{\natexlab{a}}.

\bibitem[Liu et~al.(2026{\natexlab{b}})Liu, Zhuge, Zhao, Chen, et~al.]{liu2026videoautor1}
Liu, S., Zhuge, M., Zhao, C., Chen, J., et~al.
\newblock {VideoAuto-R1}: Video auto reasoning via thinking once, answering twice.
\newblock In \emph{Proceedings of the IEEE/CVF Conference on Computer Vision and Pattern Recognition}, pp.\  32829--32839, 2026{\natexlab{b}}.

\bibitem[{OpenAI} et~al.(2024){OpenAI}, Hurst, Lerer, Goucher, et~al.]{openai2024gpt4o}
{OpenAI}, Hurst, A., Lerer, A., Goucher, A.~P., et~al.
\newblock {GPT-4o} system card.
\newblock arXiv preprint arXiv:2410.21276, 2024.

\bibitem[Press et~al.(2022)Press, Smith, and Lewis]{press2022train}
Press, O., Smith, N.~A., and Lewis, M.
\newblock Train short, test long: Attention with linear biases enables input length extrapolation.
\newblock In \emph{International Conference on Learning Representations}, 2022.

\bibitem[Ren et~al.(2015)Ren, He, Girshick, and Sun]{ren2015faster}
Ren, S., He, K., Girshick, R., and Sun, J.
\newblock {Faster R-CNN}: Towards real-time object detection with region proposal networks.
\newblock In \emph{Advances in Neural Information Processing Systems}, volume~28. Curran Associates, Inc., 2015.

\bibitem[Ryoo et~al.(2021)Ryoo, Piergiovanni, Arnab, Dehghani, and Angelova]{ryoo2021tokenlearner}
Ryoo, M., Piergiovanni, A., Arnab, A., Dehghani, M., and Angelova, A.
\newblock {TokenLearner}: Adaptive space-time tokenization for videos.
\newblock In \emph{Advances in Neural Information Processing Systems}, volume~34, pp.\  12786--12797. Curran Associates, Inc., 2021.

\bibitem[Schrittwieser et~al.(2020)Schrittwieser, Antonoglou, Hubert, Simonyan, Sifre, Schmitt, Guez, Lockhart, Hassabis, Graepel, Lillicrap, and Silver]{schrittwieser2020muzero}
Schrittwieser, J., Antonoglou, I., Hubert, T., Simonyan, K., Sifre, L., Schmitt, S., Guez, A., Lockhart, E., Hassabis, D., Graepel, T., Lillicrap, T., and Silver, D.
\newblock Mastering {Atari}, {Go}, chess and shogi by planning with a learned model.
\newblock \emph{Nature}, 588\penalty0 (7839):\penalty0 604--609, 2020.
\newblock \doi{10.1038/s41586-020-03051-4}.

\bibitem[Schulman et~al.(2017)Schulman, Wolski, Dhariwal, Radford, and Klimov]{schulman2017proximal}
Schulman, J., Wolski, F., Dhariwal, P., Radford, A., and Klimov, O.
\newblock Proximal policy optimization algorithms.
\newblock arXiv preprint arXiv:1707.06347, 2017.

\bibitem[Shao et~al.(2024)Shao, Wang, Zhu, Xu, Song, Bi, Zhang, Zhang, Li, Wu, and Guo]{shao2024deepseekmath}
Shao, Z., Wang, P., Zhu, Q., Xu, R., Song, J., Bi, X., Zhang, H., Zhang, M., Li, Y.~K., Wu, Y., and Guo, D.
\newblock {DeepSeekMath}: Pushing the limits of mathematical reasoning in open language models.
\newblock arXiv preprint arXiv:2402.03300, 2024.

\bibitem[Simonyan \& Zisserman(2014)Simonyan and Zisserman]{simonyan2014twostream}
Simonyan, K. and Zisserman, A.
\newblock Two-stream convolutional networks for action recognition in videos.
\newblock In \emph{Advances in Neural Information Processing Systems}, volume~27. Curran Associates, Inc., 2014.

\bibitem[Singh et~al.(2025)Singh, Fry, Perelman, Tart, et~al.]{singh2025gpt5}
Singh, A., Fry, A., Perelman, A., Tart, A., et~al.
\newblock {OpenAI GPT-5} system card.
\newblock arXiv preprint arXiv:2601.03267, 2025.

\bibitem[Stergiou \& Poppe(2025)Stergiou and Poppe]{stergiou2025abouttime}
Stergiou, A. and Poppe, R.
\newblock About time: Advances, challenges, and outlooks of action understanding.
\newblock \emph{International Journal of Computer Vision}, 133:\penalty0 6251--6315, 2025.
\newblock \doi{10.1007/s11263-025-02478-4}.

\bibitem[Su et~al.(2026)Su, Tang, Chen, Sun, and Chu]{su2026videocoe}
Su, Q., Tang, J., Chen, R., Sun, L., and Chu, X.
\newblock {Video-CoE}: Reinforcing video event prediction via chain of events.
\newblock arXiv preprint arXiv:2603.14935, 2026.

\bibitem[Tong et~al.(2026)Tong, Yan, Xue, Tang, Shi, Zhang, Li, and Zou]{tong2026swimbird}
Tong, J., Yan, S., Xue, H., Tang, X., Shi, K., Zhang, G., Li, R., and Zou, Y.
\newblock {SwimBird}: Eliciting switchable reasoning mode in hybrid autoregressive {MLLMs}.
\newblock arXiv preprint arXiv:2602.06040, 2026.

\bibitem[Viveiros et~al.(2026)Viveiros, Gon{\c{c}}alves, Martins, and Lindemann]{viveiros2026holding}
Viveiros, A.~G., Gon{\c{c}}alves, N., Martins, A. F.~T., and Lindemann, M.
\newblock What's holding back latent visual reasoning?
\newblock arXiv preprint arXiv:2605.18445, 2026.

\bibitem[Vondrick et~al.(2016)Vondrick, Pirsiavash, and Torralba]{vondrick2016anticipating}
Vondrick, C., Pirsiavash, H., and Torralba, A.
\newblock Anticipating visual representations from unlabeled video.
\newblock In \emph{Proceedings of the IEEE Conference on Computer Vision and Pattern Recognition}, pp.\  98--106, 2016.
\newblock \doi{10.1109/cvpr.2016.18}.

\bibitem[Wang et~al.(2026{\natexlab{a}})Wang, Liu, Liu, Du, Kawaguchi, Wang, and Pang]{wang2026nep}
Wang, H., Liu, H., Liu, X., Du, C., Kawaguchi, K., Wang, Y., and Pang, T.
\newblock Fostering video reasoning via next-event prediction.
\newblock In \emph{International Conference on Learning Representations}, volume 2026, pp.\  31524--31570, 2026{\natexlab{a}}.

\bibitem[Wang et~al.(2025{\natexlab{a}})Wang, Yu, Yuan, Mao, and Zhou]{wang2025videorft}
Wang, Q., Yu, Y., Yuan, Y., Mao, R., and Zhou, T.
\newblock {VideoRFT}: Incentivizing video reasoning capability in {MLLMs} via reinforced fine-tuning.
\newblock In \emph{Advances in Neural Information Processing Systems}, volume~38, pp.\  4350--4376. Curran Associates, Inc., 2025{\natexlab{a}}.
\newblock \doi{10.52202/085713-0155}.

\bibitem[Wang et~al.(2026{\natexlab{b}})Wang, Shi, Wang, Zhang, Wan, Gai, Ying, and Wang]{wang2026monet}
Wang, Q., Shi, Y., Wang, Y., Zhang, Y., Wan, P., Gai, K., Ying, X., and Wang, Y.
\newblock {Monet}: Reasoning in latent visual space beyond image and language.
\newblock In \emph{Proceedings of the IEEE/CVF Conference on Computer Vision and Pattern Recognition}, pp.\  12030--12040, 2026{\natexlab{b}}.

\bibitem[Wang et~al.(2025{\natexlab{b}})Wang, Gao, Gu, Pu, et~al.]{wang2025internvl35}
Wang, W., Gao, Z., Gu, L., Pu, H., et~al.
\newblock {InternVL3.5}: Advancing open-source multimodal models in versatility, reasoning, and efficiency.
\newblock arXiv preprint arXiv:2508.18265, 2025{\natexlab{b}}.

\bibitem[Wei et~al.(2022)Wei, Wang, Schuurmans, Bosma, Ichter, Xia, Chi, Le, and Zhou]{wei2022chain}
Wei, J., Wang, X., Schuurmans, D., Bosma, M., Ichter, B., Xia, F., Chi, E., Le, Q.~V., and Zhou, D.
\newblock Chain-of-thought prompting elicits reasoning in large language models.
\newblock In \emph{Advances in Neural Information Processing Systems}, volume~35, pp.\  24824--24837. Curran Associates, Inc., 2022.
\newblock \doi{10.52202/068431-1800}.

\bibitem[Wu et~al.(2026{\natexlab{a}})Wu, Yang, Yao, Zhang, Ma, Zhou, and Zhao]{wu2026mvei}
Wu, D., Yang, D., Yao, J., Zhang, H., Ma, C., Zhou, Y., and Zhao, S.
\newblock {MVEI \& EmObserver}: Empowering {MLLM}-oriented visual emotional intelligence via emotion statement judgement.
\newblock arXiv preprint arXiv:2607.21061, 2026{\natexlab{a}}.

\bibitem[Wu et~al.(2026{\natexlab{b}})Wu, Zhang, Yang, Yao, Chen, Liu, Zhao, Ma, Kang, and Zhou]{wu2026echo}
Wu, D., Zhang, X., Yang, D., Yao, J., Chen, L., Liu, Q., Zhao, S., Ma, C., Kang, Y., and Zhou, Y.
\newblock {Echo}: Towards advanced audio comprehension via audio-interleaved reasoning.
\newblock In \emph{International Conference on Learning Representations}, volume 2026, pp.\  116975--117004, 2026{\natexlab{b}}.

\bibitem[Xiao et~al.(2026)Xiao, Zhao, Kim, Li, Xu, Wu, Zhang, Xu, Chen, Tejani, Zablocki, Xu, and Xing]{xiao2026realvr}
Xiao, X., Zhao, T., Kim, Y., Li, Z., Xu, L., Wu, J., Zhang, Z., Xu, X., Chen, X., Tejani, F., Zablocki, J., Xu, J., and Xing, Y.
\newblock Rethinking latent visual reasoning: Grounding latent reasoning in visual evidence.
\newblock arXiv preprint arXiv:2609.34563, 2026.

\bibitem[{Xiaomi LLM-Core Team} et~al.(2025){Xiaomi LLM-Core Team}, Yue, Lin, Song, et~al.]{xiaomi2025mimovl}
{Xiaomi LLM-Core Team}, Yue, Z., Lin, Z., Song, Y., et~al.
\newblock {MiMo-VL} technical report.
\newblock arXiv preprint arXiv:2506.03569, 2025.

\bibitem[Xu et~al.(2023)Xu, Li, and Lu]{xu2023dynamic}
Xu, X., Li, Y.-L., and Lu, C.
\newblock Dynamic context removal: A general training strategy for robust models on video action predictive tasks.
\newblock \emph{International Journal of Computer Vision}, 131:\penalty0 3272--3288, 2023.
\newblock \doi{10.1007/s11263-023-01850-6}.

\bibitem[Yin et~al.(2024)Yin, Fu, Zhao, Li, Sun, Xu, and Chen]{yin2024survey}
Yin, S., Fu, C., Zhao, S., Li, K., Sun, X., Xu, T., and Chen, E.
\newblock A survey on multimodal large language models.
\newblock \emph{National Science Review}, 11\penalty0 (12):\penalty0 nwae403, 2024.
\newblock \doi{10.1093/nsr/nwae403}.

\bibitem[Zeng et~al.(2026)Zeng, Zhang, Zhu, Li, Wang, Ma, Zhang, Huang, Ouyang, Jiang, Yan, Wang, Zhang, Wang, and Wang]{zeng2026videoo3}
Zeng, X., Zhang, Z., Zhu, Y., Li, X., Wang, Z., Ma, C., Zhang, Q., Huang, Z., Ouyang, K., Jiang, T., Yan, Z., Wang, Y., Zhang, H., Wang, Y., and Wang, L.
\newblock {Video-o3}: Native interleaved clue seeking for long video multi-hop reasoning.
\newblock In \emph{Proceedings of the 43rd International Conference on Machine Learning}, volume 306 of \emph{Proceedings of Machine Learning Research}, pp.\  153787--153813. PMLR, 2026.

\bibitem[Zhang et~al.(2024{\natexlab{a}})Zhang, Yu, Dong, Li, Su, Chu, and Yu]{zhang2024mmllms}
Zhang, D., Yu, Y., Dong, J., Li, C., Su, D., Chu, C., and Yu, D.
\newblock {MM-LLMs}: Recent advances in multimodal large language models.
\newblock In \emph{Findings of the Association for Computational Linguistics: ACL 2024}, pp.\  12401--12430. Association for Computational Linguistics, 2024{\natexlab{a}}.
\newblock \doi{10.18653/v1/2024.findings-acl.738}.

\bibitem[Zhang et~al.(2025)Zhang, Xiong, Chen, Zhou, Huang, and Zhang]{zhang2025lists}
Zhang, X., Xiong, W., Chen, L., Zhou, T., Huang, H., and Zhang, T.
\newblock From lists to emojis: How format bias affects model alignment.
\newblock In \emph{Proceedings of the 63rd Annual Meeting of the Association for Computational Linguistics (Volume 1: Long Papers)}, pp.\  26940--26961. Association for Computational Linguistics, 2025.
\newblock \doi{10.18653/v1/2025.acl-long.1308}.

\bibitem[Zhang et~al.(2026)Zhang, Fang, and Liang]{zhang2026cosine}
Zhang, X., Fang, J., and Liang, Z.
\newblock Cosine misleads: Auxiliary losses reshape vision language models, not their latents.
\newblock arXiv preprint arXiv:2606.05753, 2026.

\bibitem[Zhang et~al.(2024{\natexlab{b}})Zhang, Li, Liu, Lee, Gui, Fu, Feng, Liu, and Li]{zhang2024llavanextvideo}
Zhang, Y., Li, B., Liu, H., Lee, Y.~J., Gui, L., Fu, D., Feng, J., Liu, Z., and Li, C.
\newblock {LLaVA-NeXT}: A strong zero-shot video understanding model.
\newblock LLaVA blog, 2024{\natexlab{b}}.
\newblock URL \url{https://llava-vl.github.io/blog/2024-04-30-llava-next-video/}.

\bibitem[Zheng et~al.(2026)Zheng, Yang, Hong, Zhao, Xu, Yang, Shen, and Yu]{zheng2026deepeyes}
Zheng, Z., Yang, M., Hong, J., Zhao, C., Xu, G., Yang, L., Shen, C., and Yu, X.
\newblock {DeepEyes}: Incentivizing ``thinking with images'' via reinforcement learning.
\newblock In \emph{International Conference on Learning Representations}, volume 2026, pp.\  126775--126798, 2026.

\bibitem[Zhu et~al.(2025)Zhu, Wang, Chen, Liu, et~al.]{zhu2025internvl3}
Zhu, J., Wang, W., Chen, Z., Liu, Z., et~al.
\newblock {InternVL3}: Exploring advanced training and test-time recipes for open-source multimodal models.
\newblock arXiv preprint arXiv:2504.10479, 2025.

\end{thebibliography}
\bibliographystyle{icml2027}
\end{document}